\documentclass[letterpaper,journal]{IEEEtran}
\usepackage{amsmath,amsfonts, amssymb, amsthm}
\usepackage{bm}
\usepackage{enumitem}
\usepackage{algorithmic}
\usepackage{algorithm}
\usepackage{array}
\usepackage[caption=false,font=normalsize,labelfont=sf,textfont=sf]{subfig}
\usepackage{textcomp}
\usepackage{stfloats}
\usepackage{url}
\usepackage{hyperref}
\usepackage{verbatim}
\usepackage{graphicx}
\usepackage{cite}
\usepackage{xcolor}
\usepackage{booktabs}
\usepackage{diagbox}
\usepackage{multirow}
\usepackage{threeparttable}
\usepackage{longtable}
\usepackage{tabularx}
\newtheorem{theorem}{Theorem}

\newtheorem{corollary}{Corollary}[theorem]
\theoremstyle{remark}
\newtheorem{remark}{Remark}

\usepackage{tabularx}
\usepackage{booktabs}
\newcounter{gaocomm}
\newcounter{Note}
\definecolor{blue-violet}{rgb}{0.00,0.75,0.90}
\definecolor{mygreen}{rgb}{0.0, 0.5, 0.0}
\definecolor{awesome}{rgb}{1.0, 0.13, 0.32}
\definecolor{bostonuniversityred}{rgb}{0.8, 0.0, 0.0}

\newcounter{wangcomm}
\definecolor{wangpurple}{rgb}{0.55, 0.15, 0.75}
\definecolor{myred}{rgb}{0.85, 0.0, 0.0}

\begin{document}

\title{VFNO: A Tensorized Volterra-Fourier Framework for Nonlinear Neural Operator Learning}

%\author{Xiaomin~Zhang, 
%        Boyue~Wang, 
%        Junbin~Gao,  
%        Qianqian~Wang, 
%        Baocai~Yin, and
%        Qingming~Huang,~\IEEEmembership{Fellow,~IEEE.}}
\author{
  Xiaomin~Zhang\textsuperscript{1},
  Boyue~Wang\textsuperscript{1},
  Junbin~Gao\textsuperscript{2}, 
  Baocai~Yin\textsuperscript{1}, and
  Qingming~Huang\textsuperscript{3}\\[1ex]
  \normalfont\normalsize
  \textsuperscript{1}Beijing Key Laboratory of Multimedia and Intelligent Software Technology, Beijing Artificial Intelligence Institute, \\
  School of Information Science and Technology, Beijing University of Technology, Beijing 100124, China \\
  \textsuperscript{2}Discipline of Business Analytics, The University of Sydney Business School, \\
  The University of Sydney, Camperdown NSW 2006, Australia \\
  \textsuperscript{3}School of Computer Science and Technology, Key Lab of Big Data Mining and Knowledge Management, \\
  University of Chinese Academy of Sciences, Beijing, 100049, China \\
  zhxm\_6758@163.com, wby@bjut.edu.cn, junbin.gao@sydney.edu.au, ybc@bjut.edu.cn, qmhuang@ucas.ac.cn 
}

% The paper headers
\markboth{VFNO: A Tensorized Volterra-Fourier Framework for Nonlinear Neural Operator Learning}
{Zhang \MakeLowercase{\textit{et al.}}: VFNO: A Tensorized Volterra-Fourier Framework for Nonlinear Neural Operator Learning}

\maketitle

\begin{abstract}
Learning solution operators for nonlinear partial differential equations (PDEs) requires simultaneously capturing non-local spatial dependencies and complex multi-modal interactions. 
Although Fourier Neural Operators (FNOs) have achieved remarkable success via global spectral convolutions, their spectral transformation remains strictly linear within each layer, delegating nonlinear modal interactions entirely to implicit pointwise activations across layers. To overcome this limitation, we propose a novel Volterra-Fourier Neural Operator (VFNO), an expressive and scalable framework that systematically integrates high-order polynomial nonlinearities into spectral operator learning. We provide a generalized multilinear spectral convolution theorem that rigorously maps arbitrary-order spatial Volterra kernels to frequency mixing subject to exact frequency conservation. To tackle the resulting high complexity, we develop structured low-rank tensor parameterization strategies based on classical tensor decompositions. Then, we prove that this strategy dramatically reduces parameter complexity from exponential scaling to linear or low-order polynomial scaling without sacrificing multilinear expressivity. Moreover, we conduct rigorous theoretical analyses on real-valued Hermitian symmetry preservation and tight complexity bounds. Comprehensive experiments on several challenging benchmarks demonstrate that the proposed method significantly outperforms existing neural operator baselines in capturing complex nonlinear dynamics. 
\end{abstract}

\begin{IEEEkeywords}
Neural operators, Volterra series, Fourier transform, tensor decomposition, Partial differential equations (PDEs). 
\end{IEEEkeywords}

\section{Introduction}
\IEEEPARstart{P}{artial} differential equations (PDEs)~\cite{PDE1, PDE2} are fundamental mathematical tools for describing complex physical processes. They are widely used in such as fluid mechanics, heat transfer, wave propagation, materials science, and reaction-diffusion systems. Conventional numerical solvers~\cite{FDM1, FEM1} treat each coefficient field, initial or boundary condition, or external forcing as a separate problem. In inverse problems, uncertainty quantification, parameter optimization, and real-time control, the same family of equations must often be solved repeatedly. The resulting computational cost can be substantial~\cite{FDM-FEM1,FDM-FEM2}. Operator learning~\cite{NOs-pami} offers a different paradigm. It learns a map from input functions to solution functions and approximates a parametric PDE solution operator from finitely many observations. 

Many PDEs of practical interest are intrinsically nonlinear~\cite{Tennie}. Their state variables evolve in space and time, and also affect their own transport, diffusion, or reaction. For instance, the quadratic advection term in the viscous Burgers equation~\cite{Burgers1} breaks linear superposition via non-vanishing cross interactions. In the spectral domain, this spatial nonlinearity manifests as bilinear or multilinear mode convolutions under frequency conservation~\cite{Callaham}, where each output Fourier mode is derived from the interaction between input modes. Similar mechanisms appear in the convective term of the Navier-Stokes equations~\cite{NS}, nonlinear reaction terms in reaction-diffusion systems~\cite{Kostianko}, and other nonlinear PDEs. 

Therefore, learning the solution operators of nonlinear PDEs requires not only the representation of global spatial dependence but also the characterization of higher-order interactions among state components or spectral modes. 

Neural operators (NOs)~\cite{NOs} provide a unified framework for learning maps between function spaces. Their parameters can be shared across discretization resolutions, allowing them to approximate continuous operators without being tied to a particular grid. The Fourier Neural Operator (FNO)~\cite{FNO} is a representative architecture for uniform grids. It parameterizes a global integral transform in the Fourier domain and evaluates nonlocal interactions via the Fast Fourier Transform (FFT). Its global receptive field, favorable computational complexity, and ability to operate across resolutions have made FNO an important backbone for data-driven PDE modeling.

However, the spectral transform in a standard FNO layer is linear in the current feature field. Specifically, each retained Fourier mode is primarily subjected to an independent linear channel transformation. Nonlinear interactions between distinct input modes are generated implicitly by pointwise activations after the inverse Fourier transform and by composition across layers. Thus, FNO can approximate nonlinear solution operators, but it does not explicitly parameterize multi-way interactions among spectral components within one operator layer. For dynamical systems dominated by strong convection or pronounced modal coupling, recovering the underlying multilinear structure through such an indirect mechanism may require greater depth and channel capacity. 

Volterra series provide a systematic mathematical framework for explicitly representing higher-order nonlinear interactions~\cite{Schetzen}. They generalize linear convolution to multilinear operators organized by interaction order: the first-order component describes linear propagation, whereas higher-order components characterize joint effects among multiple inputs~\cite{Taylor1}. In the Fourier domain, a $p$-order Volterra component couples $p$ $d$-dimensional input-frequency multi-indices and contributes to an output mode. Volterra representations can therefore describe modal interactions within the spectral operator itself, rather than relying entirely on pointwise physical-space activations to generate them implicitly. This view supplies a direct mathematical description of nonlinear spectral coupling.

Nevertheless, directly parameterizing high-order Volterra spectral kernels remains computationally prohibitive. For a $d$-dimensional field with $M$ retained modes per spatial dimension, its frequency set contains $\mathcal{O}(M^d)$ elements. Hence, a dense $p$-order spectral kernel contains $\mathcal{O}(M^{dp})$ coefficients. The parameter count grows exponentially with both $p$ and $d$. This growth prevents direct use of dense Volterra representations in high-dimensional operator learning. Thus, the central challenge is to preserve the explicit high-order nonlinear modeling capacity of Volterra representations while avoiding the exponential complexity of dense spectral kernels. 

To address this challenge, we propose the Volterra-Fourier Neural Operator (VFNO). VFNO generalizes the first-order linear Fourier transform in FNO through a truncated spectral Volterra expansion. Its first-order component preserves global linear propagation, while its higher-order components explicitly model multilinear interactions among spectral modes under the frequency-conservation constraint. To achieve scalability, VFNO parameterizes high-order spectral kernels using structured low-rank tensor decompositions, avoiding the explicit construction of full high-dimensional parameter tensors. The maximum interaction order, spectral support, and tensor rank become independently controllable modeling factors, while the computational efficiency of FFT-based processing is retained.

Our main contributions are summarized as follows:
\begin{itemize}
\item We introduce a generalized Volterra spectral operator and the corresponding VFNO architecture. It extends the first-order FNO transformation to a multilinear spectral mapping. The mapping explicitly represents higher-order modal interactions and also unifies spectral mixing, a local linear map, and pointwise nonlinear updating.

\item We develop structured tensor parameterizations of high-order Volterra spectral kernels based on CP, TT, and Tucker formats, respectively. For prescribed tensor ranks, these representations replace the exponential parameter growth of dense spectral kernels with linear or low-order polynomial scaling, enabling scalable computation of multidimensional, multi-order spectral interactions.

\item We establish a multidimensional multilinear spectral convolution formulation and systematically analyze permutation symmetry, Hermitian symmetry, parameter complexity, and computational complexity of high-order spectral kernels. We further evaluate VFNO on representative PDE benchmarks and conduct ablation studies on the interaction order, tensor format, tensor rank, and number of retained modes.
\end{itemize}

The remainder of this paper is organized as follows. Section~\ref{sec:related work} reviews neural operators, spectral operator learning, Volterra systems, and tensor decompositions. Section~\ref{sec:preliminaries} formulates the operator-learning problem and introduces FNOs, multidimensional Volterra representations, and the notation used throughout the paper. Section~\ref{sec:VFNO} presents the mathematical construction and architecture of VFNO. Section~\ref{sec:theoretical analyses} analyzes its theoretical properties. Section~\ref{sec:experiments} reports the experimental results and ablation studies. Finally, in Section~\ref{sec:conclusion}, we discuss the scope and limitations of the proposed method and conclude the paper.

\section{Related Work}
\label{sec:related work}

\subsection{Neural Operators for PDEs}
Learning-based surrogate models for PDEs have evolved from conventional neural networks defined on fixed discretizations toward neural operators that directly approximate mappings between function spaces. Early PDE surrogates typically learn finite-dimensional mappings~\cite{FDM2, FEM2} associated with a prescribed spatial or temporal discretization, which can limit their applicability when the resolution or sampling strategy changes. To overcome this grid entrapment, operator learning aims to approximate continuous, infinite-dimensional maps between Banach spaces of functions. Representative operator learning methods can be divided into three categories~\cite{NOzongshu}. 

The first is based on the universal approximation theorem. DeepONet~\cite{DeepONet} pioneered a dual-path network architecture. Specifically, it pairs a branch network for discrete input function evaluations with a trunk network for target query coordinates. To expand model capacity across complex scenarios, subsequent variants introduced several architectural enhancements. For instance, Jin et al.~\cite{MIONet} developed MIONet to handle multiple inputs via tensor products. Improved-DeepONet~\cite{Improved-DeepONet} introduces high-dimensional feature embeddings with layer-wise feature fusion to boost nonlinear expressivity. In parallel, L-DeepONet~\cite{L-DeepONet} maps functional data into compact latent spaces, reducing redundancy and enhancing generalization. 

The second category builds upon integral kernel transforms. Li et al.~\cite{FNO} introduced FNO, parameterizing the integration kernel directly in the frequency domain. By truncating high frequencies via FFT, FNO achieves computationally efficient global convolutions. Conversely, Graph Neural Operator (GNO)~\cite{GNO} and its multi-level extension MGNO~\cite{MGNO} perform integral evaluations over spatial graphs. This design enables effective nonlocal modeling on unstructured meshes and irregular geometries. Additionally, the Wavelet Neural Operator (WNO)~\cite{WNO} deploys multi-scale wavelet bases. It provides joint spatiotemporal and frequency localization, outperforming global Fourier multipliers in capturing sharp gradients and discontinuities. 

The third class comprises transformer-based neural operators driven by attention mechanisms. Early architectures like GK-Transformer, developed by Cao et al.~\cite{GK-Transformer}, revealed the mathematical connection between scaled dot-product attention and Petrov-Galerkin integral transforms. Building upon this insight, General Neural Operator Transformer (GNOT)~\cite{GNOT} and OFormer~\cite{OFormer} introduce cross-attention and gating modules. These designs effectively decouple continuous query coordinates from irregular input meshes, substantially improving feature capture across multi-scale physical fields and heterogeneous domains. 

\subsection{Fourier Neural Operators}
By evaluating global spectral convolutions via the FFT, FNO~\cite{FNO} has achieved remarkable success . On this basis, numerous architectural variants have emerged to broaden the scope of FNO across challenging physical domains. To capture multi-scale interactions and phase boundaries in porous media, Wen et al.~\cite{U-FNO} proposed U-FNO by embedding a two-step U-Net path directly within the spectral layers. To mitigate parameter explosion and stabilize deep operator architectures, Tran et al.~\cite{F-FNO} introduced the Factorized FNO (F-FNO), decoupling multi-dimensional Fourier transforms along independent spatial axes. Adaptive FNO (AFNO)~\cite{AFNO} imposes a block-diagonal structure on channel-mixing weights and sparsifies frequency modes via soft-thresholding to achieve efficient token mixing for high-resolution visual tasks. Furthermore, Amortized FNO (AM-FNO)~\cite{AM-FNO} deploys an amortized neural parameterization using Kolmogorov-Arnold Networks (KAN)~\cite{KAN} or orthogonal-embedded MLPs to generate continuous Fourier-space kernels, thus accommodating arbitrary frequency modes with a fixed parameter budget. 

\textbf{Distinction of VFNO:} Despite their architectural diversity, existing FNO-based models treat the spectral transformation within each layer as a strictly linear mapping with respect to the input modal coefficients. Under this linear formulation, nonlinear modal interactions cannot occur directly within the spectral kernel. Instead, they are delegated entirely to pointwise physical activations and cascaded across deep layer compositions. In contrast, VFNO breaks this linear formulation by explicitly parameterizing high-order multilinear spectral convolutions under exact frequency conservation, enabling direct, layer-wise nonlinear modal interactions within the spectral operator itself. 

\subsection{Volterra Series and Its Applications}
The Volterra functional series, originating from the foundational work of Vito Volterra~\cite{Volterra} and subsequently formalized by Schetzen~\cite{Schetzen}, provides a mathematically rigorous foundation for characterizing non-linear dynamical systems with memory. Regarded as a functional generalization of the Taylor series~\cite{Taylor1, Taylor2}, it expands an arbitrary non-linear response into a convergent sum of homogeneous multilinear integral operators. Due to its analytic foundation and universal approximation capability for fading-memory systems, the Volterra formulation has been widely applied across diverse scientific and engineering disciplines. In the domain of biomedical dynamics, Kostoglou et al.~\cite{Kostoglou} successfully utilized Volterra-type functional expansions to identify non-linear physiological systems and neuronal spike dynamics. In non-linear signal processing and system identification~\cite{Schoukens}, recent advances in regularized kernel estimation and low-rank tensor decompositions~\cite{Dallalibera, Batselier} have revitalized high-order Volterra modeling by significantly alleviating the curse of dimensionality. 

In the frequency domain, the Fourier transform of a Volterra kernel provides an explicit representation of multi-frequency nonlinear interactions~\cite{Taylor1}. By mapping time-domain convolutions into multilinear spectral products, frequency domain Volterra models offer an effective framework for analyzing nonlinear frequency response characteristics. In radio-frequency engineering, pruned generalized complex Volterra models have been developed for the characterization and compensation of nonlinear distortion in RF amplifiers~\cite{Bocciarelli}. In aeroelastic applications, regularized discrete-time Volterra models~\cite{Skyvulstad} have been identified from wind-tunnel measurements to model nonlinear self-excited aerodynamic forces of bridge deck sections. 

\textbf{Distinction of VFNO:} Classical Volterra studies primarily estimate heuristic low-order kernels for finite-dimensional input-output records. By comparison, VFNO bridges continuous operator learning with high-order Volterra theory, directly capturing high-order nonlinear modal interactions within continuous function spaces. 

\subsection{Tensor Factorization for Operator Learning}
Recently, tensor factorization and decomposition techniques have received widespread attention in operator learning to reduce computational and memory costs. Within reduced-order regression, POD-DeepONet~\cite{POD-DeepONet} introduces proper orthogonal decomposition into DeepONet. It spans the output space with precomputed POD modes, using the branch network solely to infer generalized expansion coefficients. For spectral operators, Tran et al.~\cite{F-FNO} developed the Factorized FNO (F-FNO), which separates multidimensional Fourier operations along individual spatial axes to drastically lower model complexity and stabilize deeper networks. Building on separable representations, D-FNO~\cite{D-FNO} expands high-dimensional latent states into rank-1 tensor products, utilizing the separability of FFT to reduce high-dimensional computational overhead. Moving beyond axial separation, Tucker-FNO~\cite{Tucker-FNO} decomposes high-dimensional FNOs into sequences of 1D operators via Tucker factorization, reducing convolution costs without sacrificing expressive power. To scale to fine meshes, MG-TFNO~\cite{MG-TFNO} pairs multi-grid domain decomposition with global tensor factorization of Fourier parameters. Furthermore, TensorGRaD~\cite{TensorGRaD} compresses backpropagation updates through Tucker-based low-rank factorization and gradient sparsification, substantially mitigating memory costs during operator training. 

\textbf{Distinction of VFNO:} Despite their architectural diversity, existing spectral operator frameworks retain spectral transformations that are linear with respect to the modal coefficients. Conversely, VFNO applies structured tensor decompositions directly to high-order Volterra kernels. It factorizes the exponentially growing coupling space into compact multilinear operations, reducing the complexity. The formulation explicitly captures nonlinear interactions among spectral modes. 

\section{Preliminaries} \label{sec:preliminaries}
In this section, we establish the mathematical foundations of infinite-dimensional operator learning, review the standard FNO paradigm, and introduce the spatial domain Volterra series expansion. For clarity and convenience, Appendix A provides a primary mathematical notations and operator definitions employed throughout the paper. 

\subsection{Problem Formulation}
Let ${\cal A}$ and ${\cal U}$ be Banach spaces of functions defined on the bounded spatial domains $D \subset {\mathbb{R}^{{d}}}$, representing the admissible input and output function spaces, respectively. The input function $a \in {\cal A}$ may represent an initial condition, a coefficient field, a boundary condition, or an external forcing term, while $u\in\mathcal{U}$ denotes the corresponding output or solution field. 

The objective of neural operator learning is to approximate the mapping of ground-truth $\mathcal{G}:\mathcal{A}\to\mathcal{U}$ from a finite set of observations $\left\{ {{a^{(b)}},{u^{(b)}}} \right\}_{b = 1}^{N_b}$, where $u^{(b)}=\mathcal{G}(a^{(b)})$. We seek a parameterized neural operator $\mathcal{G}_{\theta}$ that approximates $\mathcal{G}$, with $\theta  \in \Theta $ denoting the trainable parameters in a finite-dimensional parameter space $\Theta$. The parameters $\theta$ are learned by minimizing
\begin{align}
    \min_{\theta} \frac{1}{N_b} \sum_{b=1}^{N} \left\Vert{} \mathcal{G}_{\theta}(a^{(b)}) - u^{(b)} \right\Vert{}_{\mathcal{U}}^2,
\end{align}
where $\|\cdot\|_{\mathcal{U}}$ denotes the norm on the Banach space
$\mathcal{U}$, typically taken to be the $L^2(D;\mathbb{R}^{d_u})$ norm. 

\subsection{Fourier Neural Operators}
Following the standard Neural Operator (NO) construction, we introduce a latent function space $\mathcal{V}$ and decompose $\mathcal{G}_\theta$ into a lifting operator, a sequence of NO layers, and a projection operator. Accordingly, the NO framework encompasses the following structures:
\begin{enumerate}
    \item \textbf{Lifting Operator:} Perform mapping $\mathcal{P}:\mathcal{A}\left( {D,{\mathbb{R}^{{d_a}}}} \right) \to \mathcal{V}\left( {D,{\mathbb{R}^{{d_v}}}} \right)$, which is mainly used to map the input function to the high-dimensional latent space. It is generally recommended to select ${d_v} > {d_a}$. 
    
    \item \textbf{NO layers:} The execution of mapping $\mathcal{L}:\mathcal{V}\left( {D,{\mathbb{R}^{{d_v}}}} \right) \to \mathcal{V}\left( {D,{\mathbb{R}^{{d_v}}}} \right)$ is required. The purpose of this is to capture global or non-local dependencies through integral transformation. And then, for $l = 1,2, \ldots ,L$, each NO layer ${\mathcal{L}^{\left( l \right)}}$ can be expressed as
\begin{align}
        &{v^{\left( {l + 1} \right)}}\left( x \right)  \label{Eq3} \\
        &:= \sigma \left( {W^{\left( l \right)}}{v^{\left( l \right)}}\left( x \right) \right.
        \left. + \bigl( {\mathcal{K}\left( {a;\phi } \right){v^{\left( l \right)}}} \bigr)\left( x \right) \right),\forall x \in D, \notag
\end{align}
where $\sigma $ is a nonlinear activation function, ${W^{(l)}}{v^{\left( l \right)}}\left( x \right)$ is the residual connection, and $\mathcal{K}$ represents the kernel integration operator, which is parameterized with $\phi $ by a neural network as
\begin{align}
        &\left( {\mathcal{K}\left( {a;\phi } \right){v^{\left( l \right)}}} \right)\left( x \right): = \label{Eq:kernel operator} \\
        &\qquad\quad \int_D {\kappa \left( {x,y,a\left( x \right),a\left( y \right);\phi } \right){v^{\left( l \right)}}\left( y \right)dy} ,\forall x \in D, \notag
    \end{align}
    where $\kappa $ is an integral kernel. We assume that $dy$ defaults to the Lebesgue measure on ${\mathbb{R}^{{d_v}}}$. 
    
    \item \textbf{Projection Operator:} The execution of mapping $\mathcal{Q}:\mathcal{V}\left( {D,{\mathbb{R}^{{d_v}}}} \right) \to \mathcal{U}\left( {D,{\mathbb{R}^{{d_u}}}} \right)$ is to be undertaken. Its main function is concerned with mapping the final hidden representation, ${v^{\left( L \right)}}\left( x \right)$, back to the designated output function space. Typically we have ${d_v} > {d_u}$. 
\end{enumerate}

Consequently, NO can be expressed as 
\begin{equation}
    {\mathcal{G}_\theta }: = \mathcal{Q} \circ {\mathcal{L}^{\left( L \right)}} \circ {\mathcal{L}^{\left( {L - 1} \right)}} \circ  \cdots  \circ {\mathcal{L}^{\left( 1 \right)}} \circ \mathcal{P}. \label{Eq5}
\end{equation}

Fourier Neural Operators (FNOs) instantiate the kernel integral operator $\mathcal{K}$ directly in Fourier domain with a convolution operator, satisfying the translation-invariant condition, i.e., $\kappa_{\phi} (x,y,a(x),a(y)) = \kappa_{\phi} (x - y)$. Invoking the convolution theorem, the Fourier integral operator can be written as
\begin{align}
    \left( {\mathcal{K}\left( {a;\phi } \right){v^{\left( l \right)}}} \right)\left( x \right): &= \int_{D} \kappa_{\phi}(x - y) v^{(l)}(y)dy \\
    &= \mathcal{F}^{-1} \left( \mathcal{F}(\kappa_{\phi}) \cdot \mathcal{F}(v^{(l)}) \right) (x), \forall x \in D, \notag 
\end{align}
where $\mathcal{F}$ the Fourier transform and $\mathcal{F}^{-1}$ its inverse. FNO parameterizes the Fourier transform of a periodic kernel function $\kappa$ by $\mathcal{R}_{\phi}(k)$ such that $\mathcal{R}_{\phi}(k)=\mathcal{F}(\kappa)(k)$ for frequency mode $k \in D$. Accordingly, the iterative update in a standard FNO layer is formulated as
\begin{align}
    v^{(l+1)}(x) &:= \sigma \left( W^{(l)} v^{(l)}(x) \right. \\
    &\qquad\quad \left. + \mathcal{F}^{-1} \bigl( \mathcal{R}^{(l)}_{\phi}(k) \cdot \mathcal{F} (v^{(l)})(k) \bigr)(x) \right),\forall x \in D. \notag
\end{align}

By truncating the high-frequency components and retaining the low-frequency modes, FNO efficiently captures macroscopic global features while remaining invariant to grid resolution. However, the standard FNO inherently relies on linear spectral convolutions, fundamentally limiting its expressive capacity for modelling the explicit multi-linear, high-order interactions ubiquitous in complex dynamical systems. 

\subsection{Volterra Series}
The Volterra series provides a rigorous mathematical framework for modeling nonlinear dynamical systems. It can be interpreted as a generalized Taylor series equipped with memory, extending standard linear convolution to higher-order multi-linear interactions. For a discrete one-dimensional (1D) latent feature signal $v[n]$, the Volterra series expansion expresses the response $v'[n]$ as an infinite sum of multidimensional convolutions:
\begin{align}
    v'[n] = &h_0 + \sum_{\tau} h_1[\tau]v[n-\tau] \label{eq:1D volterra}\\
    &+ \sum_{p=2}^{\infty} \sum_{\tau_1, \dots, \tau_p} 
    h_p[\tau_1, \dots, \tau_p] \prod_{j=1}^{p} v[n-\tau_j], \notag
\end{align}
where $h_0$ is a constant zeroth-order bias term, and $h_p$ represents the $p$-th order Volterra kernel, which characterizes the $p$-way nonlinear interactions among shifted inputs. The index $n$ denotes the discrete spatial location, while $\tau_j$ denotes the relative-displacement index of the $j$-th input branch with respect to the output location $n$. Corresponding to operator learning, $n$ means the discrete spatial index corresponding to the spatial coordinate $x$, i.e., the $n$-th grid point $x_n$. Thus, $v[n]=v(x_n)$ denotes the value of the latent feature at the $n$-th spatial grid point, and $v[n-\tau_j]$ represents the latent feature evaluated at the spatial location displaced by $\tau_j$ from $n$.

The first-order term $h_1$ recovers the classical linear convolution, while the higher-order terms ($p \ge 2$) explicitly delineate the polynomial nonlinearities. Despite its theoretical elegance, the direct application of the Volterra series suffers from a severe curse of dimensionality. The degrees of freedom in the $p$-th order kernel grow exponentially as $\mathcal{O}(K_1^p)$, where $K_1$ is the memory length or spatial receptive field size. This exponential parameter explosion renders higher-order Volterra operators computationally intractable in practical scenarios, necessitating advanced tensor decomposition techniques and frequency-domain accelerations. 

\section{Volterra-Fourier Neural Operators} \label{sec:VFNO}

\subsection{Motivation: From Linear to Multilinear Spectral Operators}

While FNOs have demonstrated strong capability in learning mappings between infinite-dimensional function spaces, their spectral transformation remains linear with respect to the input feature within each operator layer. Consequently, interactions among multiple spectral components are not explicitly parameterized, but are instead induced indirectly through pointwise nonlinearities and the composition of multiple layers. It restricts their ability to capture explicit high-order, multi-way interactions governing complex physical dynamics. Conversely, Volterra series provide a natural mathematical framework for addressing this limitation by explicitly representing nonlinear interactions through higher-order multilinear terms. However, as the number of kernel coefficients grows exponentially with the interaction order and the size of the receptive field, the direct spatial domain implementation of high-order Volterra operators faces serious obstacles. 

This inherent contradiction motivates the core pursuit of this work: How can we systematically integrate the expressive capacity of high-order Volterra expansions into the neural operator framework without succumbing to exponential computational intractability? 

To address this challenge, we propose lifting the Volterra series into the frequency domain, thereby constructing the Volterra-Fourier Neural Operator (VFNO) framework. Specifically, by establishing the generalized multilinear spectral convolution theorem, high-order spatial convolutions are transformed into structured frequency-mixing operations governed by frequency-conservation constraints. Furthermore, we parameterize the resulting high-dimensional spectral kernels through structured low-rank tensor decompositions, including \textit{Canonic-Polyadic (CP)}~\cite{CP}, \textit{Tensor-Train (TT)}~\cite{TT}, and \textit{Tucker}~\cite{Tucker} decompositions. In summary, this work enables the explicit modeling of high-order nonlinear interactions while retaining the inherent advantages of Fourier operators and alleviating computational complexity through low-rank tensorization.

\subsection{1D Volterra Series and Its Spectral Representation}

Consider a one-dimensional input signal $v[n]$, defined for
$0\leq n<T$ and extended periodically with period $T$. As defined
in~\eqref{eq:1D volterra}, the classical Volterra series expresses
the output $v'[n]$ as a polynomial expansion of the input with memory.

The second-order Volterra term is
\begin{align}
v'_2[n]
&=
\sum_{\tau_1=0}^{T-1}
\sum_{\tau_2=0}^{T-1}
h_2[\tau_1,\tau_2]\,
v[n-\tau_1]\,
v[n-\tau_2],
\label{Eq2}
\end{align}
where all signal indices are interpreted modulo $T$. This term
describes a quadratic interaction between two circularly shifted
copies of the input signal.

Denote by $V[k]$ and $V'_2[k]$ the Fourier transform of $v[n]$ and $v'_2[n]$, respectively, then we have 
\begin{theorem}[Bilinear Spectral Convolution]
\label{thm:bilinear}
Under the DFT convention, the DFT of the second-order Volterra
term satisfies
\begin{align}
V'_2[k]
&=
\frac{1}{T}
\sum_{\substack{
0\leq m_1,m_2<T\\
m_1+m_2\equiv k\;(\mathrm{mod}\;T)}}
H_2[m_1,m_2]\,
V[m_1]V[m_2].
\label{Eq9}
\end{align}
Thus, two input frequencies $m_1$ and $m_2$ contribute to the
output frequency $k$ precisely when
$m_1+m_2\equiv k\pmod T$.
\end{theorem}

\begin{proof}
Using the inverse DFT, each shifted signal can be written as
\begin{align}
v[n-\tau_j]
&=
\frac{1}{T}
\sum_{m_j=0}^{T-1}
V[m_j]
\exp\left(
\frac{2\pi\mathrm{i}}{T}
m_j(n-\tau_j)
\right), j\in\{1,2\}.
\label{eq:shifted_inverse_dft}
\end{align}
Substituting~\eqref{eq:shifted_inverse_dft} into~\eqref{Eq2} and
interchanging the finite sums gives
\begin{align}
v'_2[n]
&=
\frac{1}{T^2}
\sum_{m_1=0}^{T-1}
\sum_{m_2=0}^{T-1}
V[m_1]V[m_2]
\exp\left(
\frac{2\pi\mathrm{i}}{T}(m_1+m_2)n
\right)
\nonumber\\
&\quad\times
\sum_{\tau_1=0}^{T-1}
\sum_{\tau_2=0}^{T-1}
h_2[\tau_1,\tau_2]
\exp\left(
-\frac{2\pi\mathrm{i}}{T}
(m_1\tau_1+m_2\tau_2)
\right). \notag
\end{align}
The final double sum is
$H_2[m_1,m_2]$ by the definition of 2D DFT. Therefore,
\begin{align}
v'_2[n]
=
\frac{1}{T^2}
\sum_{m_1=0}^{T-1}
\sum_{m_2=0}^{T-1}
&H_2[m_1,m_2]\,
V[m_1]V[m_2] \notag\\
&\exp\left(
\frac{2\pi\mathrm{i}}{T}(m_1+m_2)n
\right).
\label{eq:second_order_inverse_form}
\end{align}

Taking the DFT of~\eqref{eq:second_order_inverse_form} (with respect to $n$) yields
\begin{align}
V'_2[k]
&=
\frac{1}{T^2}
\sum_{m_1=0}^{T-1}
\sum_{m_2=0}^{T-1}
H_2[m_1,m_2]\,
V[m_1]V[m_2]
\nonumber\\
&\quad\times
\sum_{n=0}^{T-1}
\exp\left(
\frac{2\pi\mathrm{i}}{T}
(m_1+m_2-k)n
\right). \notag
\end{align}
By DFT orthogonality,
\begin{align}
\sum_{n=0}^{T-1}
\exp\left(
\frac{2\pi\mathrm{i}}{T}qn
\right)
&=
\begin{cases}
T, & q\equiv0\pmod T,\\
0, & \text{otherwise}.
\end{cases} \notag
\end{align}
Consequently, only frequency pairs satisfying
$m_1+m_2\equiv k\pmod T$ remain, and hence
\begin{align}
V'_2[k]
&=
\frac{1}{T}
\sum_{\substack{
0\leq m_1,m_2<T\\
m_1+m_2\equiv k\;(\mathrm{mod}\;T)}}
H_2[m_1,m_2]\,
V[m_1]V[m_2]. \notag
\end{align}
This proves the result.
\end{proof}

This result can be generalized to the $p$-th order Volterra term 
\begin{align}
V'_p[k] &= \frac1{T^{p-1}}\hspace{-0.3cm}\sum_{\substack{0\leq m_1,...,m_p<T\\
m_1+\cdots+m_p\equiv k (\mathrm{mod}\;T)}}\hspace{-1.0cm}H_p\left[m_1, \dots, m_{p}\right]  \prod_{j=1}^{p} V[m_j]. \label{eq:16}
\end{align}
which is the special case of the general results presented in Theorem~\ref{Them:2}. The $p$-th order Volterra expansion acts as a frequency mixing mechanism. It allows $p$ distinct input frequencies ($m_1, \dots, m_p$) to interact and synthesize a new output frequency $k$, subject to the strict frequency conservation constraint $\sum_{j=1}^{p} m_j = k \pmod T$. 

One of benefits offered by the multilinear spectral convolution formula \eqref{eq:16} is to provide a fast algorithm to calculate Volterra series $v'_p[n]$ in the spectral domain by applying the inverse DFT over $V'_p[k]$. 

In the learning setting, instead of learning the spatial convolution kernel $h_p[\tau_1, ..., \tau_p]$, one can learn the spectral kernel $H_p[m_1, ..., m_p]$. The $p$-dimensional kernel $H_p$ acts as a frequency-dependent complex weight that governs the gain and phase shift of this specific $p$-way multi-linear interaction. 

\subsection{2D Spatial Volterra Series} 
\label{sec:2D volterra}

The Volterra series naturally generalizes to two-dimensional signals,
such as images and spatial feature maps, by modeling nonlinear
interactions across the two spatial coordinates.

Let \(G=(\mathbb Z/T\mathbb Z)^2\) denote the two-dimensional periodic spatial domain, and let $v:G\to\mathbb C$ be an input feature signal. We write
\[
\mathbf n=(n_1,n_2),
\qquad
\boldsymbol\tau_j=(\tau_{1,j},\tau_{2,j})\in G
\]
for the spatial location and the $j$-th spatial lag, respectively.
All spatial subtraction is interpreted componentwise modulo $T$.

The nonlinear output $v'[\mathbf n]$ of a spatial Volterra system is
\begin{align}
v'[\mathbf n]
&=
h_0
+
\sum_{p=1}^{\infty}
\sum_{\boldsymbol\tau_1,\ldots,\boldsymbol\tau_p\in G}
h_p[\boldsymbol\tau_1,\ldots,\boldsymbol\tau_p]
\prod_{j=1}^{p}
v[\mathbf n-\boldsymbol\tau_j].
\label{2d-volterra}
\end{align}

For a fixed order $p$, the kernel
\(
h_p:G^p\to\mathbb C
\)
is indexed by $p$ two-dimensional lag vectors. Equivalently, it can
be represented as an order-$2p$ tensor with $T^{2p}$ entries:
\[
\mathcal H_p = [h_p[\boldsymbol\tau_1,\ldots,\boldsymbol\tau_p]]_{\boldsymbol{\tau}_j\in G: 1\leq j\leq p}
\in
\underbrace{
\mathbb C^{T\times T\times\cdots\times T}
}_{2p\ \text{modes}}.
\]
Thus, the number of unconstrained kernel parameters grows
exponentially with the Volterra order $p$, motivating structured or
low-rank tensor parameterizations.

The expansion terms in~\eqref{2d-volterra} are interpreted as follows. 
\begin{itemize}
    \item \textbf{Zeroth-Order Term $h_0$:} A constant bias term. 
    \item \textbf{First-Order Term $h_1$ (Linear Component):} 
    \begin{align}
        \sum_{\tau_1, \tau_2} h_1[\tau_1, \tau_2] v[n_1 - \tau_1, n_2 - \tau_2]. \notag
    \end{align}
    $h_1[\tau_1, \tau_2]$ is the first-order kernel, which describes how the input $v[n_1, n_2]$ linearly affects the output $v'[n_1, n_2]$. This is analogous to convolution with a 2D filter. 
    \item \textbf{Higher-Order Terms $h_p$ (Nonlinear Components):} For $p \ge 2$, $h_p$ is the $p$-th order term, which characterizes the nonlinear interactions of $p$ shifted inputs, weighted by the $p$-th order kernel $h_p[\tau_{1,1}, \dots, \tau_{1,p}; \tau_{2,1}, \dots, \tau_{2,p}]$. Specifically, for $p = 2$, the second-order term is given by 
    \begin{align}
        v'_2[n_1, n_2]=&\sum_{\substack{\tau_{1,1}, \tau_{1,2} \\ \tau_{2,1}, \tau_{2,2}}} h_2[\tau_{1,1}, \tau_{1,2}; \tau_{2,1}, \tau_{2,2}] \notag \\
        & v[n_1-\tau_{1,1}, n_2-\tau_{2,1}] v[n_1-\tau_{1,2}, n_2-\tau_{2,2}]. \notag
    \end{align}
    where $h_2$ is fundamentally a 4D tensor governing the interaction between two 2D spatial shifts $(\tau_{1,1}, \tau_{2,1})$ and $(\tau_{1,2}, \tau_{2,2})$. 
\end{itemize}

\subsection{Generalization to $d$-Dimensional Volterra Series} 
To accommodate arbitrarily high-dimensional physical systems such as 3D flow fields and 4D spacetime dynamics over spatial domains $D \subset {\mathbb{R}^{{d}}}$, we formulate the general $d$-dimensional discrete Volterra series. For a $d$-D latent feature field $v[n_1, n_2, \dots, n_d]$ with periodic boundary conditions, we consider the following memory-dependent nonlinear response $v'[n_1, n_2, \dots, n_d]$ (up to $P$-th order, $P>1$), %expressed as 
\begin{align}
    &v'[n_1, \dots, n_d] = h_0 + \sum_{\tau_1,\tau_2, \dots, \tau_d} h_1[\tau_{1},\tau_2, \dots, \tau_{d}] \nonumber \\
    &\qquad\quad \cdot v[n_1-\tau_{1}, n_2-\tau_2, \dots, n_d-\tau_{d}] \nonumber \\
    &\qquad\quad + \sum_{p=2}^{P} \sum_{\substack{\tau_{1,1}, \dots, \tau_{1,p}\\\vdots\\\tau_{d,1}, \dots, \tau_{d,p}}} \nonumber  h_p[\tau_{1,1}, \dots, \tau_{1,p}; \dots; \tau_{d,1}, \dots, \tau_{d,p}] \nonumber \\
    &\qquad\quad \cdot \prod_{j=1}^{p} v[n_1-\tau_{1,j}, \dots, n_d-\tau_{d,j}]. \label{eq:nd_volterra}
\end{align}

Without loss of generality, we can assume all the Volterra spatial kernels $h_p$ are permutation-invariant kernels, as guaranteed by Theorem~\ref{thm:volterra-symmetrization}, that is, for any $p$-th permutation $\rho\in\mathcal{S}_p$, the kernel $h_p$ satisfies
\[
h_p[\boldsymbol\tau_1, \cdots, \boldsymbol\tau_p] = h_p[\boldsymbol\tau_{\rho(1)}, \cdots, \boldsymbol\tau_{\rho(p)}].
\]
We therefore assume, without loss of generality, that the kernels are symmetric under permutations of their spatial-lag vectors.  In fact, in learning kernels, this property can be exploited to parameterize the kernels in terms of functional CP decomposition, e.g., 
\[
h_p[\boldsymbol\tau_1, \cdots, \boldsymbol\tau_p] = \sum^R_{r=1} \psi^{(r)}_1\circ \psi^{(r)}_2 \circ \cdots \circ \psi^{(r)}_p.
\]
To ensure permutation invariance of the above CP decomposition, we take a shared component $\psi^{(r)} = \psi^{(r)}_j: j=1, ..., p$, for all $r=1, ..., R$, that is,
\begin{align}
h_p[\boldsymbol\tau_1, \cdots, \boldsymbol\tau_p] = \sum^R_{r=1} \psi^{(r)}(\boldsymbol\tau_1)\circ \psi^{(r)}(\boldsymbol\tau_2) \circ \cdots \circ \psi^{(r)}(\boldsymbol\tau_p). \label{Eq:new21}
\end{align}

%{\color{red}
The parameter savings can be quantified by counting the stored kernel and factor entries. Let $K_q$ denote the spatial memory length along dimension $q$, as used below. Each spatial factor then contains $\prod_{q=1}^{d}K_q$ entries, whereas a dense $p$-th order kernel contains $\prod_{q=1}^{d}K_q^p$ entries. A CP representation with $R$ components and independent factors across its $p$ branches stores $pR\prod_{q=1}^{d}K_q$ entries. By sharing the factor across all branches within each component, the symmetric representation in \eqref{Eq:new21} stores only $R\prod_{q=1}^{d}K_q$ entries. Thus, for a prescribed $R$, the storage complexity is reduced from $\mathcal{O}(\prod_{q=1}^{d}K_q^p)$ to $\mathcal{O}(R\prod_{q=1}^{d}K_q)$. 

In the corresponding $d$-dimensional frequency domain, let $\mathbf{k}=(k_1,k_2,\dots,k_d)\in \mathbb{Z}^d$ and $\mathbf{m}_j=(m_{1,j},m_{2,j},\dots,m_{d,j})$ denote the output and $j$-th input frequency multi-indices, respectively. The spectral representation generalizes Theorem \ref{thm:bilinear} to multi-dimensional frequency mixing and is given by, see Theorem~\ref{Them:2},
\begin{equation}
    V'_p[\mathbf{k}] =\frac1{T^{d(p-1)}} \sum_{\substack{0\leq \mathbf{m}_1,...,\mathbf{m}_p<T\\
\mathbf{m}_1+\cdots+\mathbf{m}_p\equiv \mathbf{k} (\mathrm{mod}\;T)}}\hspace{-1.0cm} H_p[\mathbf{m}_1, \dots, \mathbf{m}_{p}] \prod_{j=1}^p V[\mathbf{m}_j].
\end{equation}
Here, the constraint $\mathbf{k} = \sum_{j=1}^{p} \mathbf{m}_j$ enforces the frequency conservation relationship across all $d$ dimensions, equivalently expressed component-wise as 
\begin{align}
    k_q =  \sum_{j=1}^{p} m_{q,j}, \quad q \in \{1, \dots, d\}.
\end{align}
Besides, $H_p$ is the $(d \times p)$-dimensional DFT of the kernel $h_p$. This generalized formulation reveals that each $d$-dimensional output frequency $\mathbf{k}$ is generated by the $p$-way interaction of input frequencies $\mathbf{m}_1, \mathbf{m}_2,\dots,\mathbf{m}_p$, weighted by the corresponding spectral kernel $H_p$. 

Following the truncation procedure introduced previously, let $K_q$ represent the memory length along the $q$-th dimension, where $q \in \{1, 2, \dots, d\}$. The $p$-th order kernel $h_p$ can then be represented as a $p$-order tensor with $d$ dimensions, characterizing multilinear interactions across the spatial and temporal dimensions. However, the resulting parameter complexity scales as $\mathcal{O}(\prod_{q=1}^{d} K_q^p)$, which grows rapidly with both the dimensionality $d$ and the Volterra order $p$. Therefore, the tensor decomposition strategies and frequency-domain acceleration techniques developed in the previous sections are essential for efficient model optimization. 

In our operator learning context, for the computational efficiency, instead of learning spatial kernel $h_p$, we propose to parameterize spectral kernel $H_p$ for each order $p\leq P$. For details, see the next subsection.

\subsection{Model Architecture}

Direct parameterization of the $d$-dimensional spectral kernel $H_p$ in the frequency domain incurs an intractable parameter complexity of $\mathcal{O}(M^{dp})$, where $M$ is the number of Fourier modes retained per dimension. To construct an efficient and scalable Neural Operator, we propose the Volterra-Fourier Neural Operator (VFNO) framework, which synergistically integrates the frequency-domain Volterra expansion with structured low-rank tensor decompositions. 

\begin{figure*}
    \centering
    \includegraphics[width=0.9\linewidth]{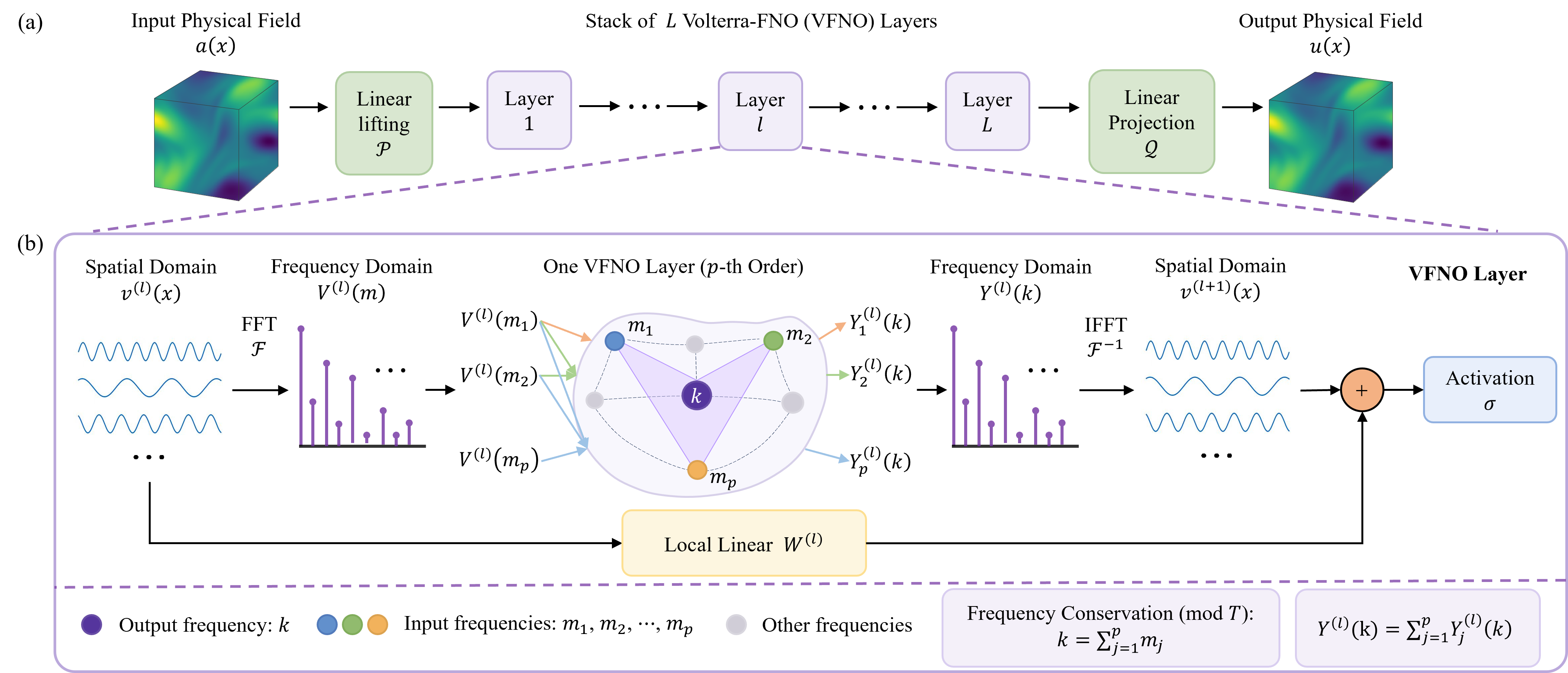}
    \caption{(a) Overall architecture of the proposed Volterra-Fourier Neural Operator (VFNO); (b) Internal workflow of a single $p$-th order VFNO layer, illustrating multi-frequency modal interactions under spectral conservation. }
    \label{fig:VFNO}
\end{figure*}

Following the classical architecture of FNOs, the proposed VFNO consists of three core modules in sequence: a lifting layer $\mathcal{P}$, a stack of $L$ specialized Volterra-Fourier operator layers $\{\mathcal{L}^{(l)}\}_{l=1}^L$, and a projection layer $\mathcal{Q}$, as shown in Fig. \ref{fig:VFNO}. Accordingly, the overall operator can be written as 
\begin{equation}
    {\mathcal{G}_\theta }: = \mathcal{Q} \circ {\mathcal{L}^{\left( L \right)}} \circ {\mathcal{L}^{\left( {L - 1} \right)}} \circ  \cdots  \circ {\mathcal{L}^{\left( 1 \right)}} \circ \mathcal{P}. \notag
\end{equation}
Specifically, the lifting operator first maps the input physical field to a high-dimensional latent space, which is then iteratively propagated through the Volterra-Fourier blocks before being projected back to the target solution space. The forward pass of a single VFNO layer consists of three main stages: 
\begin{enumerate}
    \item \textbf{Spectral Transformation:} The continuous latent feature field $v(x)$ is discretized and mapped to the frequency domain via the Fast Fourier Transform (FFT), yielding its spectral representation $V[\mathbf{m}]$. The high-frequency modes are truncated by retaining only the lower $M$ modes across each of the $d$ dimensions, capturing macroscopic global features while preserving discretization invariance. 
    
    \item \textbf{Tensor-Decomposed Volterra Mixing:} To compute the $p$-th order nonlinear frequency interaction without explicitly constructing the dense tensor $H_p$, we parameterize the kernel using structured tensor decomposition. Assuming a CP decomposition with rank $R$, the spectral kernel is factorized as 
    \begin{equation}
        H_p = \sum_{r=1}^R \Psi_1^{(r)} \circ \Psi_2^{(r)} \circ \dots \circ \Psi_p^{(r)},
    \end{equation}
    where $\Psi_j^{(r)}$ denotes the spectral factor vector of the $j$-th interacting branch for the $r$-th rank component. 
    When incorporating the intrinsic permutation symmetry of the kernel (see Theorem~\ref{thm:volterra-symmetrization}) and the symmetric CP decomposition as defined in~\eqref{Eq:new21}, these factor vectors can be fully shared between all branches $\Psi_j^{(r)} = \Psi^{(r)}$, where each $\Psi^{(r)}$ satisfies Hermitian symmetry, see Subsection~\ref{Subsec:D}. This factorization reduces the parameter complexity from $\mathcal{O}(M^{dp})$ to $\mathcal{O}(pRM^d)$, effectively resolving the curse of dimensionality while preserving the capacity to model multi-way global frequency interactions. 
    
    \item \textbf{Inverse Transformation and Residual Connection:} The total spectral response is accumulated across all truncated interaction orders up to $P$ defined as 
    \begin{align}
        V'[\mathbf{k}] = \sum_{p=1}^P V'_p[\mathbf{k}]. 
    \end{align}
    The continuous spectral representation $V'(k)$ is obtained from the discrete spectral coefficients $V'[\mathbf{k}]$ through the corresponding spectral reconstruction and is used as input to the inverse FFT (IFFT). Then it is mapped back to the spatial domain. Concurrently, a local linear transform $W$ acts on the incoming latent feature $v(x)$ as a residual connection. 
\end{enumerate}

Thus, the feature field is updated from the $l$-th to the $(l+1)$-th VFNO layer by applying a nonlinear activation $\sigma$, given by
\begin{align}
    v^{(l+1)}(\mathbf{x}) &:= \sigma \left( W^{(l)} v^{(l)}(\mathbf{x}) \right. \\
    &\qquad \left. + \mathcal{F}^{-1}\bigl( V'^{(l)}(\mathbf{k}) \bigr)(\mathbf{x}) \right), \forall \mathbf{x} \in D. \notag
\end{align}

In this work, our model architecture employed is consistent with that of AM-FNO~\cite{AM-FNO}, which utilises residual connections and replaces the linear mapping $W^{(l)} v^{(l)}(\mathbf{x})$ such that 
\begin{align}
    &v^{(l+1)}(\mathbf{x})= \sigma_l \biggl(v^{(l)}(\mathbf{x})+ \\
    &\qquad  W_2^{(l)}\sigma\Bigl(W_1^{(l)} \mathcal{F}^{-1}\bigl(V'^{(l)}(\mathbf{k})\bigr)(\mathbf{x})+ b_1^{(l)}\Bigr)+ b_2^{(l)}\biggr), \mathbf{x} \in D, \notag
\end{align}
where $W_1^{(l)}$ and $W_2^{(l)}$ are learnable pointwise linear transformations, and $b_1^{(l)}$ and $b_2^{(l)}$ are their corresponding biases. The activation $\sigma_l$ equals $\sigma$ in all intermediate layers and the identity in the final operator layer. 

By leveraging spectral convolutions for global integration and Volterra expansions for explicit polynomial non-linearity, the proposed VFNO framework achieves superior expressivity in modeling complex infinite-dimensional mappings. 

\section{Theoretical Analyses} \label{sec:theoretical analyses}

This section presents a comprehensive theoretical treatment of the proposed VFNO framework. We begin by establishing the generalized multi-linear spectral convolution theorem that rigorously characterizes high-order Volterra operators in the frequency domain. And then, we investigate the algebraic permutation invariance of higher-order kernels and its profound implications for parameterization. Subsequently, we analyze the Hermitian symmetry constraints essential for real-valued signal processing, revealing fundamental structural limitations in high-dimensional settings. Finally, we derive strict upper bounds on computational complexity and parameter efficiency, demonstrating how tensor factorization enables the critical reduction from exponential to linear scaling. 

To maintain mathematical rigor while ensuring notational compactness, we consistently adopt multi-index vector notation for the $d$-dimensional space in the following formulations. Specifically, let $\mathbf{n} = (n_1, \dots, n_d)$ denote a discrete spatial index, $\boldsymbol{\tau}_j=(\tau_{1,j}, \dots, \tau_{d,j})$ denote the spatial shift vector of the $j$-th interacting branch, and $\mathbf{m}_j$ alongside $\mathbf{k}$ represent the $d$-dimensional frequency vectors. 

\subsection{Generalized Multi-linear Spectral Convolution Theorem}

Theorems~\ref{thm:bilinear} characterizes the bilinear convolution structures of second-order Volterra terms in the frequency domain, respectively. In this subsection, we generalize these results to arbitrary order $p$ and arbitrary dimensionality $d$, establishing the generalized multi-linear spectral convolution theorem. 

Let
\[
G=(\mathbb Z/T\mathbb Z)^d,
\qquad
N=|G|=T^d,
\]
and let $v:G\to\mathbb C$ be a $d$-dimensional periodic discrete
signal. For $p\geq 1$, let $h_p:G^p\to\mathbb C$ be a $p$-th order
Volterra kernel, and define
\[
v'_p[\mathbf n]
=
\sum_{\boldsymbol\tau_1,\ldots,\boldsymbol\tau_p\in G}
h_p[\boldsymbol\tau_1,\ldots,\boldsymbol\tau_p]
\prod_{j=1}^{p}v[\mathbf n-\boldsymbol\tau_j],
\]
where all vector operations are componentwise modulo $T$. Denote by $V[\mathbf k]$, $V'_p[\mathbf k]$ and $H_p[\mathbf m_1,\ldots,\mathbf m_p]$ DFTs of $v[\mathbf{n}]$, $v'_p[\mathbf{n}]$ and the kernel $h_p[\boldsymbol\tau_1,\ldots,\boldsymbol\tau_p]$, respectively. Their relation can be presented as:
\begin{theorem}[Generalized Multilinear Spectral Convolution Theorem]\label{Them:2}
The DFT of $v'_p$ is given by
\begin{align}
V'_p[\mathbf k]
=
\frac{1}{N^{p-1}}
\sum_{\substack{
\mathbf m_1,\ldots,\mathbf m_p\in G\\
\mathbf m_1+\cdots+\mathbf m_p
\equiv\mathbf k\;(\mathrm{mod}\;T)}}
\hspace{-1.0cm}H_p[\mathbf m_1,\ldots,\mathbf m_p]
\prod_{j=1}^{p}V[\mathbf m_j].
\end{align}
Equivalently, the normalization factor is
$N^{1-p}=T^{-d(p-1)}$.
\end{theorem}

\begin{proof}
Under the DFT convention, the inverse transform is
\[
v[\mathbf n]
=
\frac{1}{N}
\sum_{\mathbf m\in G}
V[\mathbf m]
\exp\left(
\frac{2\pi\mathrm{i}}{T}
\langle\mathbf m,\mathbf n\rangle
\right).
\]
Hence, for each $j$,
\[
v[\mathbf n-\boldsymbol\tau_j]
=
\frac{1}{N}
\sum_{\mathbf m_j\in G}
V[\mathbf m_j]
\exp\left(
\frac{2\pi\mathrm{i}}{T}
\langle\mathbf m_j,\mathbf n-\boldsymbol\tau_j\rangle
\right).
\]
Substituting these inverse transforms into the Volterra term and
interchanging the finite sums gives
\begin{align*}
v'_p[\mathbf n]
&=
\frac{1}{N^p}
\sum_{\mathbf m_1,\ldots,\mathbf m_p\in G}
\Bigg[
\sum_{\boldsymbol\tau_1,\ldots,\boldsymbol\tau_p\in G}
h_p[\boldsymbol\tau_1,\ldots,\boldsymbol\tau_p] \\
&\qquad\qquad\times
\exp\left(
-\frac{2\pi\mathrm{i}}{T}
\sum_{j=1}^{p}
\langle\mathbf m_j,\boldsymbol\tau_j\rangle
\right)
\Bigg]
\prod_{j=1}^{p}V[\mathbf m_j] \\
&\qquad\qquad\times
\exp\left(
\frac{2\pi\mathrm{i}}{T}
\left\langle
\sum_{j=1}^{p}\mathbf m_j,\mathbf n
\right\rangle
\right).
\end{align*}
The expression in square brackets is
$H_p[\mathbf m_1,\ldots,\mathbf m_p]$. Therefore,
\begin{align*}
v'_p[\mathbf n]
=
\frac{1}{N^p}
\sum_{\mathbf m_1,\ldots,\mathbf m_p\in G}
&H_p[\mathbf m_1,\ldots,\mathbf m_p]
\prod_{j=1}^{p}V[\mathbf m_j]
\\
&\exp\left(
\frac{2\pi\mathrm{i}}{T}
\left\langle
\sum_{j=1}^{p}\mathbf m_j,\mathbf n
\right\rangle
\right).
\end{align*}
Taking the DFT with respect to $\mathbf n$ yields
\begin{align*}
V'_p[\mathbf k]
&=
\frac{1}{N^p}
\sum_{\mathbf m_1,\ldots,\mathbf m_p\in G}
H_p[\mathbf m_1,\ldots,\mathbf m_p]
\prod_{j=1}^{p}V[\mathbf m_j] \\
&\qquad\times
\sum_{\mathbf n\in G}
\exp\left(
\frac{2\pi\mathrm{i}}{T}
\left\langle
\sum_{j=1}^{p}\mathbf m_j-\mathbf k,\mathbf n
\right\rangle
\right).
\end{align*}
By orthogonality of the characters of $G$,
\[
\sum_{\mathbf n\in G}
\exp\left(
\frac{2\pi\mathrm{i}}{T}
\langle\mathbf q,\mathbf n\rangle
\right)
=
\begin{cases}
N, & \mathbf q\equiv\mathbf 0\pmod T,\\
0, & \text{otherwise}.
\end{cases}
\]
Thus, only tuples satisfying
$\mathbf m_1+\cdots+\mathbf m_p\equiv\mathbf k\pmod T$
remain, and consequently
\[
V'_p[\mathbf k]
=
\frac{1}{N^{p-1}}
\sum_{\substack{
\mathbf m_1,\ldots,\mathbf m_p\in G\\
\mathbf m_1+\cdots+\mathbf m_p
\equiv\mathbf k\;(\mathrm{mod}\;T)}}
\hspace{-1.0cm}H_p[\mathbf m_1,\ldots,\mathbf m_p]
\prod_{j=1}^{p}V[\mathbf m_j].
\]
\end{proof}

\begin{remark}[Frequency Conservation]
The $p$-th order Volterra operator preserves the total frequency content. That to say that the output frequency $\mathbf{k}$ is synthesized strictly by input frequencies whose vector sum equals $\mathbf{k} \pmod T$. 
This generalizes the classical convolution theorem (where $p=1$ implies $\mathbf{m}_1 = \mathbf{k}$) and the bilinear case (where $p=2$ implies $\mathbf{m}_1 + \mathbf{m}_2 = \mathbf{k}$). 
\end{remark}

\begin{remark}[Spectral Localization]
For band-limited kernels, when $H_p[\mathbf{m}_1,\ldots,\mathbf{m}_p] = 0$ for any $\Vert{}\mathbf{m}_j\Vert{}_\infty > M$, the output $V'_p[\mathbf{k}]$ strictly depends on the components of the input frequency $V$ within the $M$-infinity norm neighborhood of the origin, enabling efficient truncated computations. 
\end{remark}

\subsection{Algebraic Permutation Invariance of Higher-Order Kernels}

The structural symmetry of high-order Volterra kernels is of significance in two respects. Firstly, it reflects the fundamental time-invariance (spatial-invariance) of physical systems. Secondly, it provides a critical avenue for dimensionality reduction in parameterization. This subsection rigorously establishes this permutation invariance and its algebraic manifestation in the frequency domain. 

The lag-based form of a Volterra kernel follows from translation
invariance. A separate symmetry arises because each factor in a
single-input Volterra term is a shifted copy of the same input.
Since multiplication is commutative, permutations of the lag
arguments do not change the associated input product. Consequently,
only the symmetrized component of the kernel is identifiable, and
the kernel may be taken to be permutation invariant without loss
of generality.

\begin{theorem}[Symmetrization of Volterra Kernels]
\label{thm:volterra-symmetrization}
Let $h_p:G^p\to\mathbb C$ be a $p$-th order kernel for the
single-input Volterra term
\[
v'_p[\mathbf n]
=
\sum_{\boldsymbol\tau_1,\ldots,\boldsymbol\tau_p\in G}
h_p[\boldsymbol\tau_1,\ldots,\boldsymbol\tau_p]
\prod_{j=1}^{p}
v[\mathbf n-\boldsymbol\tau_j].
\]
Define the symmetrized kernel by
\begin{align}
h_p^{\mathrm{sym}}
[\boldsymbol\tau_1,\ldots,\boldsymbol\tau_p]
=
\frac{1}{p!}
\sum_{\rho\in\mathcal S_p}
h_p[
\boldsymbol\tau_{\rho(1)},\ldots,
\boldsymbol\tau_{\rho(p)}
].
\end{align}
Then $h_p$ and $h_p^{\mathrm{sym}}$ define the same Volterra
operator. Hence, without loss of generality, the kernel may be
chosen to satisfy
\[
h_p^{\mathrm{sym}}
[\boldsymbol\tau_1,\ldots,\boldsymbol\tau_p]
=
h_p^{\mathrm{sym}}
[\boldsymbol\tau_{\rho(1)},\ldots,
 \boldsymbol\tau_{\rho(p)}]
\]
for every $\rho\in\mathcal S_p$.

Moreover, if $H_p^{\mathrm{sym}}$ is the multidimensional DFT of
$h_p^{\mathrm{sym}}$, then
\[
H_p^{\mathrm{sym}}
[\mathbf m_1,\ldots,\mathbf m_p]
=
H_p^{\mathrm{sym}}
[\mathbf m_{\rho(1)},\ldots,
 \mathbf m_{\rho(p)}]
\]
for every $\rho\in\mathcal S_p$.
\end{theorem}

\begin{proof}
For brevity, define
\[
P(\mathbf n;\boldsymbol\tau_1,\ldots,\boldsymbol\tau_p)
=
\prod_{j=1}^{p}
v[\mathbf n-\boldsymbol\tau_j].
\]
Because multiplication is commutative,
\[
P(\mathbf n;\boldsymbol\tau_1,\ldots,\boldsymbol\tau_p)
=
P(\mathbf n;
\boldsymbol\tau_{\rho(1)},\ldots,
\boldsymbol\tau_{\rho(p)})
\]
for every $\rho\in\mathcal S_p$. Therefore,
\begin{align*}
&\sum_{\boldsymbol\tau_1,\ldots,\boldsymbol\tau_p}
h_p^{\mathrm{sym}}
[\boldsymbol\tau_1,\ldots,\boldsymbol\tau_p]
P(\mathbf n;\boldsymbol\tau_1,\ldots,\boldsymbol\tau_p)
\\
&\quad=
\frac{1}{p!}
\sum_{\rho\in\mathcal S_p}
\sum_{\boldsymbol\tau_1,\ldots,\boldsymbol\tau_p}
h_p[
\boldsymbol\tau_{\rho(1)},\ldots,
\boldsymbol\tau_{\rho(p)}
]
P(\mathbf n;\boldsymbol\tau_1,\ldots,\boldsymbol\tau_p).
\end{align*}
For each $\rho$, relabeling the dummy lag variables shows that the
inner sum equals the Volterra term generated by $h_p$. Averaging
over the $p!$ permutations therefore leaves the output unchanged.

The frequency-domain result follows because the multidimensional
DFT commutes with permutations of the lag variables.
\end{proof}

\begin{corollary}[Parameter Reduction]
Permutation symmetry reduces the effective degrees of freedom of $H_p$ from $\mathcal{O}(M^{dp})$ to $\mathcal{O}\binom{M^d + p - 1}{p}$, corresponding to the number of multisets of size $p$ drawn from $M^d$ frequency bins.
\end{corollary}

\begin{corollary}[Symmetric Tensor Decomposition] \label{cor:symmetric_cp_parameters}
The symmetric structure allows high-order tensors to fully share factor matrices across all modes during low-rank factorizations. Taking the CP decomposition as an example, a completely symmetric kernel tensor permits an efficient expansion using identical factor vectors: 
\begin{align}
    H_p \approx \sum_{r=1}^R \underbrace{\Psi^{(r)} \circ \dots \circ \Psi^{(r)}}_{p \text{ times}}, \label{eq:cp_decomposition}
\end{align}
where $\Psi^{(r)} \in \mathbb{C}^{M^d}$. This property facilitates the complete sharing of factor vectors across all $p$ modes. Not only mitigates the curse of dimensionality inherent in high-order polynomial expansions, but it also removes the linear dependence on the interaction order $p$ for parameter storage. Consequently, the parameter complexity is drastically reduced from the naive $\mathcal{O}(M^{dp})$ and the standard CP decomposition's $\mathcal{O}(pR M^d)$ down to strictly $\mathcal{O}(R M^d)$. 
\end{corollary}

\subsection{Hermitian Symmetry}\label{Subsec:D}

Frequency-domain representations of real-valued physical fields must
satisfy Hermitian symmetry. For Volterra--Fourier operators, this
requires a joint conjugate symmetry across all kernel-frequency
arguments. The following theorem characterizes this condition for
the canonical permutation-symmetric Volterra kernel.

\begin{theorem}[Hermitian Symmetry Preservation]
\label{thm:Hermitian}
Let $h_p:G^p\to\mathbb C$ be a permutation-symmetric
$p$-th order Volterra kernel. Let $H_p$ denote its $pd$-dimensional
DFT. Then the following statements are equivalent:
\begin{enumerate}
    \item $h_p$ is real-valued;
    \item $H_p$ satisfies the joint Hermitian symmetry
    \begin{align}
    H_p[-\mathbf m_1,\ldots,-\mathbf m_p]
    =
    \overline{H_p[\mathbf m_1,\ldots,\mathbf m_p]};
    \end{align}
    \item for every real-valued input $v$, the corresponding
    $p$-th order output $v'_p$ is real-valued, or equivalently,
    \begin{align}
    V'_p[-\mathbf k]
    =
    \overline{V'_p[\mathbf k]}.
    \end{align}
\end{enumerate}
All frequency negations and additions are interpreted componentwise
modulo $T$.
\end{theorem}

\begin{proof}
We first show the equivalence of the first two statements. By
definition,
\begin{align*}
&H_p[\mathbf m_1,\ldots,\mathbf m_p] \\
=&
\sum_{\boldsymbol\tau_1,\ldots,\boldsymbol\tau_p\in G}
\hspace{-0.4cm}h_p[\boldsymbol\tau_1,\ldots,\boldsymbol\tau_p]
\exp\left(
-\frac{2\pi\mathrm{i}}{T}
\sum_{j=1}^{p}
\langle\mathbf m_j,\boldsymbol\tau_j\rangle
\right).
\end{align*}
If $h_p$ is real-valued, then
\begin{align*}
&\overline{H_p[\mathbf m_1,\ldots,\mathbf m_p]}\\
=&
\sum_{\boldsymbol\tau_1,\ldots,\boldsymbol\tau_p\in G}
\hspace{-0.4cm}h_p[\boldsymbol\tau_1,\ldots,\boldsymbol\tau_p]
\exp\left(
\frac{2\pi\mathrm{i}}{T}
\sum_{j=1}^{p}
\langle\mathbf m_j,\boldsymbol\tau_j\rangle
\right)\\
=&
H_p[-\mathbf m_1,\ldots,-\mathbf m_p].
\end{align*}
Conversely, the joint Hermitian symmetry of $H_p$, together with
the inverse DFT, implies that $h_p$ is real-valued. Hence,
statements 1 and 2 are equivalent.

Now suppose that $v$ is real-valued. Its DFT satisfies
\[
V[-\mathbf m]=\overline{V[\mathbf m]}.
\]
Using the $p$-th order spectral Volterra representation,
\[
V'_p[\mathbf k]
=
\frac{1}{N^{p-1}}
\sum_{\substack{
\mathbf m_1,\ldots,\mathbf m_p\in G\\
\mathbf m_1+\cdots+\mathbf m_p
\equiv\mathbf k\;(\mathrm{mod}\;T)}}
\hspace{-1.0cm}H_p[\mathbf m_1,\ldots,\mathbf m_p]
\prod_{j=1}^{p}V[\mathbf m_j],
\]
we evaluate the output at $-\mathbf k$:
\begin{align*}
V'_p[-\mathbf k]
&=
\frac{1}{N^{p-1}}
\sum_{\substack{
\mathbf m_1,\ldots,\mathbf m_p\in G\\
\mathbf m_1+\cdots+\mathbf m_p
\equiv-\mathbf k\;(\mathrm{mod}\;T)}}
\hspace{-1.0cm}H_p[\mathbf m_1,\ldots,\mathbf m_p]
\prod_{j=1}^{p}V[\mathbf m_j].
\end{align*}
Applying the change of variables
$\mathbf m_j=-\mathbf r_j$ gives
\begin{align*}
V'_p[-\mathbf k]
&=
\frac{1}{N^{p-1}}
\sum_{\substack{
\mathbf r_1,\ldots,\mathbf r_p\in G\\
\mathbf r_1+\cdots+\mathbf r_p
\equiv\mathbf k\;(\mathrm{mod}\;T)}}
\hspace{-1.0cm}H_p[-\mathbf r_1,\ldots,-\mathbf r_p]
\prod_{j=1}^{p}V[-\mathbf r_j]\\
&=
\frac{1}{N^{p-1}}
\sum_{\substack{
\mathbf r_1,\ldots,\mathbf r_p\in G\\
\mathbf r_1+\cdots+\mathbf r_p
\equiv\mathbf k\;(\mathrm{mod}\;T)}}
\hspace{-1.0cm}\overline{H_p[\mathbf r_1,\ldots,\mathbf r_p]}
\prod_{j=1}^{p}\overline{V[\mathbf r_j]}\\
&=
\overline{V'_p[\mathbf k]}.
\end{align*}
Thus, statement 2 implies statement 3.

Finally, suppose statement 3 holds for every real-valued input.
Write
\[
h_p=h_p^{\mathrm{R}}+\mathrm{i}h_p^{\mathrm{I}},
\]
where both components are real and permutation symmetric. The
imaginary part of the spatial output is
\[
\sum_{\boldsymbol\tau_1,\ldots,\boldsymbol\tau_p\in G}
h_p^{\mathrm{I}}
[\boldsymbol\tau_1,\ldots,\boldsymbol\tau_p]
\prod_{j=1}^{p}
v[\mathbf n-\boldsymbol\tau_j].
\]
By assumption, this homogeneous polynomial vanishes for every
real-valued input $v$. Uniqueness of polynomial coefficients,
together with permutation symmetry of the kernel, implies
$h_p^{\mathrm{I}}=0$. Hence $h_p$ is real-valued, proving that
statement 3 implies statement 1.
\end{proof}

\begin{remark}
Permutation symmetry and Hermitian symmetry are distinct.
Permutation symmetry exchanges the kernel arguments, whereas
Hermitian symmetry jointly negates all frequency arguments and
takes the complex conjugate. Both constraints may be imposed
simultaneously.
\end{remark}

\begin{remark}
At a self-conjugate frequency tuple satisfying
\[
(-\mathbf m_1,\ldots,-\mathbf m_p)
\equiv
(\mathbf m_1,\ldots,\mathbf m_p)
\pmod T,
\]
the Hermitian condition requires
$H_p[\mathbf m_1,\ldots,\mathbf m_p]$ to be real-valued. This
includes the zero-frequency tuple and, when $T$ is even, appropriate
Nyquist-frequency tuples.
\end{remark}

Let $T$ be even, and define the set of self-conjugate frequency
vectors by
\[
\mathcal K_{\mathrm{sc}}
:=
\left\{
\mathbf k\in(\mathbb Z/T\mathbb Z)^d:
-\mathbf k\equiv\mathbf k\pmod T
\right\}.
\]
Then we define
\[
\mathcal K_{\mathrm{sc}}
=
\left\{
\mathbf k=(k_1,\ldots,k_d):
k_q\in\{0,T/2\}
\text{ for every }q
\right\}.
\]

\begin{theorem}[Self-Conjugate Frequency Characterization]
\label{thm:real-components}

If $v$ is real-valued, then
\[
V[\mathbf k]\in\mathbb R
\qquad
\text{for every }\mathbf k\in\mathcal K_{\mathrm{sc}}.
\]
In particular, these $2^d$ self-conjugate modes consist of the DC
mode $\mathbf k=\mathbf 0$ and $2^d-1$ mixed Nyquist modes.

Suppose, in addition, that the spectral Volterra kernel satisfies
\[
H_p[-\mathbf m_1,\ldots,-\mathbf m_p]
=
\overline{H_p[\mathbf m_1,\ldots,\mathbf m_p]}.
\]
Then the corresponding output spectrum satisfies
\[
V'_p[\mathbf k]\in\mathbb R
\qquad
\text{for every }\mathbf k\in\mathcal K_{\mathrm{sc}}.
\]
\end{theorem}

\begin{proof}
A frequency vector $\mathbf k$ is self-conjugate precisely when
\[
-\mathbf k\equiv\mathbf k\pmod T.
\]
Because $T$ is even, the solutions in each coordinate are
$k_q=0$ and $k_q=T/2$. Hence,
\[
\mathcal K_{\mathrm{sc}}=\{0,T/2\}^d.
\]

Since $v$ is real-valued, its DFT satisfies
\[
V[-\mathbf k]=\overline{V[\mathbf k]}.
\]
For $\mathbf k\in\mathcal K_{\mathrm{sc}}$, we have
$-\mathbf k\equiv\mathbf k\pmod T$, and therefore
\[
V[\mathbf k]
=
V[-\mathbf k]
=
\overline{V[\mathbf k]}.
\]
Thus, $V[\mathbf k]$ is real-valued.

By Theorem~\ref{thm:Hermitian}, the conjugate symmetry of the
spectral kernel implies
\[
V'_p[-\mathbf k]
=
\overline{V'_p[\mathbf k]}.
\]
Evaluating this identity at a self-conjugate frequency gives
\[
V'_p[\mathbf k]
=
V'_p[-\mathbf k]
=
\overline{V'_p[\mathbf k]},
\]
so $V'_p[\mathbf k]$ is also real-valued.
\end{proof}

\begin{remark}[Kernel coefficients at self-conjugate tuples]
The reality of $V'_p[\mathbf k]$ at a self-conjugate output
frequency does not require every kernel coefficient contributing
to that output to be real. Non-self-conjugate frequency tuples
occur in conjugate pairs.

A kernel coefficient must itself be real when its complete
frequency tuple is self-conjugate:
\[
(-\mathbf m_1,\ldots,-\mathbf m_p)
\equiv
(\mathbf m_1,\ldots,\mathbf m_p)
\pmod T.
\]
In particular, this holds when
$\mathbf m_j\in\mathcal K_{\mathrm{sc}}$ for every $j$, because
then
\[
H_p[\mathbf m_1,\ldots,\mathbf m_p]
=
\overline{H_p[\mathbf m_1,\ldots,\mathbf m_p]}.
\]
If the kernel is also permutation symmetric, the same conclusion
holds whenever joint negation maps the tuple to one of its
permutations.
\end{remark}
 
\subsection{Complexity Bound and Efficient Parameter Factorization}

Direct parameterization of high-order Volterra operators faces the curse of dimensionality. This subsection establishes strict bounds on computational complexity and parameter count, demonstrating how tensor factorization achieves the critical reduction from exponential to linear scaling. 

\subsubsection{Theoretical Complexity Bounds}

\begin{theorem}[Naive Unfactorized Forward Complexity]
\label{thm:unfactorized-complexity}
Consider a scalar-valued $d$-dimensional signal sampled at $s$
points per dimension, so that the spatial grid contains \(
N=s^d\) points. Let $\Lambda_M\subseteq(\mathbb Z/s\mathbb Z)^d$ be the
retained frequency set, with $M$ retained modes per dimension and
\(|\Lambda_M|=M^d.\) Assume that the $p$-th order spectral Volterra kernel is unfactorized and that its spectral interaction is evaluated by
directly enumerating all admissible frequency tuples.

Then the forward-pass complexity is bounded by
\begin{align}
\mathcal O\left(
s^d\log(s^d)+M^{dp}
\right)
=
\mathcal O\left(
d\,s^d\log s+M^{dp}
\right).
\end{align}
The storage complexity of a fully dense spectral kernel is
$\mathcal O(M^{dp})$.
\end{theorem}

\begin{proof}
The forward pass consists of three principal steps.

\paragraph{Input FFT.}
A $d$-dimensional FFT on a grid containing $N=s^d$ points requires
\[
\mathcal O(N\log N)
=
\mathcal O(d\,s^d\log s)
\]
arithmetic operations.

\paragraph{Volterra spectral interaction.}
Let
\(K:=|\Lambda_M|=M^d\)
denote the total number of retained frequency vectors. For an output
frequency $\mathbf k\in\Lambda_M$, define the admissible interaction
set
\[
\mathcal A_{\mathbf k}
=
\left\{
(\mathbf m_1,\ldots,\mathbf m_p)\in\Lambda_M^p:
\sum_{j=1}^{p}\mathbf m_j
\equiv\mathbf k\pmod s
\right\}.
\]
Once $\mathbf m_1,\ldots,\mathbf m_{p-1}$ are selected, the
frequency-conservation constraint uniquely determines
\[
\mathbf m_p
\equiv
\mathbf k-\sum_{j=1}^{p-1}\mathbf m_j
\pmod s.
\]
The determined frequency contributes only if
$\mathbf m_p\in\Lambda_M$. Consequently,
\(
|\mathcal A_{\mathbf k}|
\leq
K^{p-1}.
\)
A direct evaluation of
\[
V'_p[\mathbf k]
=
\frac{1}{N^{p-1}}
\sum_{(\mathbf m_1,\ldots,\mathbf m_p)
      \in\mathcal A_{\mathbf k}}
H_p[\mathbf m_1,\ldots,\mathbf m_p]
\prod_{j=1}^{p}V[\mathbf m_j]
\]
therefore requires at most
$\mathcal O(K^{p-1})$ arithmetic operations for each retained
output frequency.

Since there are $K$ retained output frequencies, the total cost of
the spectral interaction is bounded by
\[
\mathcal O(K\cdot K^{p-1})
=
\mathcal O(K^p)
=
\mathcal O(M^{dp}).
\]

\paragraph{Output inverse FFT.}
After inserting the retained output modes into the full spectral
grid, the inverse FFT has complexity
\[
\mathcal O(N\log N)
=
\mathcal O(d\,s^d\log s).
\]

Combining the FFT, dense spectral interaction, and inverse FFT
costs gives
\[
\mathcal O\left(
d\,s^d\log s+M^{dp}
\right).
\]
A fully dense kernel contains one coefficient for each tuple in
$\Lambda_M^p$, giving storage complexity
$\mathcal O(K^p)=\mathcal O(M^{dp})$.
\end{proof}

\begin{remark}
The term $\mathcal O(M^{dp})$ is an upper bound for direct
enumeration of an unfactorized kernel; it is not a universal lower
bound. Separable, low-rank, sparse, or otherwise structured kernels
may admit substantially lower computational and storage costs.
\end{remark}

\begin{remark}
The theorem suppresses channel dimensions. If every interaction
independently combines $p$ input channels into an output channel,
a fully dense implementation may introduce an additional factor
of order $C_{\mathrm{out}}C_{\mathrm{in}}^p$. The exact channel
factor depends on the architecture.
\end{remark}

\begin{theorem}[Parameter Complexity Bounds]
\label{thm:parameter-complexity}
Let $\Lambda_M$ be a retained frequency set that is closed under
negation, with $M$ modes per spatial dimension and
\(K:=|\Lambda_M|=M^d.\)
Consider a dense $p$-th order spectral Volterra kernel
\[
H_p:\Lambda_M^p\to\mathbb C.
\]
Then the following parameter counts hold.
\begin{enumerate}
    \item Without symmetry constraints, $H_p$ contains $K^p=M^{dp}$
    complex coefficients, corresponding to $2K^p$ real scalar
    degrees of freedom.

    \item If $H_p$ is permutation invariant, the number of independent
    complex coefficients is
    \begin{align}
    C_p
    :=
    \binom{K+p-1}{p}
    =
    \binom{M^d+p-1}{p}.
    \end{align}
    Thus, before imposing Hermitian symmetry, the kernel has $2C_p$
    real scalar degrees of freedom.

    \item If $H_p$ also satisfies the joint Hermitian condition
    \[
    H_p[-\mathbf m_1,\ldots,-\mathbf m_p]
    =
    \overline{H_p[\mathbf m_1,\ldots,\mathbf m_p]},
    \]
    then it has exactly $C_p$ real scalar degrees of freedom.
\end{enumerate}
For fixed $p$ and large $M$,
\(
C_p
\sim
\frac{M^{dp}}{p!}.
\) Hence, permutation and Hermitian symmetry reduce the dense kernel
from $2M^{dp}$ to approximately $M^{dp}/p!$ real scalar degrees of
freedom.
\end{theorem}

\begin{proof}
An unconstrained kernel assigns one complex coefficient to each
ordered tuple
\[
(\mathbf m_1,\ldots,\mathbf m_p)\in\Lambda_M^p.
\]
Since $|\Lambda_M|=K$, there are $K^p$ ordered tuples and therefore
$K^p$ complex, or $2K^p$ real, scalar degrees of freedom.

Under permutation invariance, coefficients that differ only by a
permutation of their $p$ frequency arguments are identified. Each
independent coefficient is therefore indexed by a multiset of
cardinality $p$ drawn from the $K$ retained frequency vectors. The
number of such multisets is
\[
C_p=\binom{K+p-1}{p}.
\]
Thus, the permutation-symmetric kernel has $C_p$ independent complex
coefficients, corresponding to $2C_p$ real scalar degrees of freedom.

It remains to count the effect of Hermitian symmetry. Joint frequency
negation defines an involution on the set of frequency multisets:
\[
\{\mathbf m_1,\ldots,\mathbf m_p\}
\longmapsto
\{-\mathbf m_1,\ldots,-\mathbf m_p\}.
\]
Let $F_p$ denote the number of multisets fixed by this involution.
The remaining $C_p-F_p$ multisets form
\[
\frac{C_p-F_p}{2}
\]
non-self-conjugate pairs.

For each non-self-conjugate pair, Hermitian symmetry determines one
coefficient as the complex conjugate of the other. Such a pair
therefore contributes one complex coefficient, or two real scalar
degrees of freedom. Each of the $F_p$ fixed multisets must have a
real-valued coefficient and therefore contributes one real scalar
degree of freedom. The total number of real degrees of freedom is
\[
2\left(\frac{C_p-F_p}{2}\right)+F_p=C_p.
\]

Finally, for fixed $p$ and $K\to\infty$,
\[
\binom{K+p-1}{p}
\sim
\frac{K^p}{p!}.
\]
Substituting $K=M^d$ gives
\[
C_p\sim\frac{M^{dp}}{p!},
\]
which proves the result.
\end{proof}

\begin{remark}
Permutation symmetry follows from symmetrizing the repeated-input
Volterra kernel, not from spatial invariance. Spatial invariance
produces the lag-based convolutional representation, whereas
permutation symmetry identifies reorderings of the $p$ input
arguments.
\end{remark}

\begin{remark}
Self-conjugate kernel indices are not limited to tuples containing
only DC or Nyquist modes. For example, the multiset
$\{\mathbf m,-\mathbf m\}$ is fixed by joint negation.

More generally, suppose $\Lambda_M$ contains $q_\mathrm{sc}$ individually
self-conjugate modes and $(K-q_\mathrm{sc})/2$ non-self-conjugate frequency
pairs. Then the number $F_p$ of self-conjugate multisets is
\[
F_p
=
[z^p]\,
(1-z)^{-q_\mathrm{sc}}
(1-z^2)^{-(K-q_\mathrm{sc})/2},
\]
where $[z^p]$ denotes extraction of the coefficient of $z^p$.
\end{remark}

\subsubsection{Tensor Factorization Formulation}

\begin{theorem}[Symmetric CP Complexity]
Let $N=s^d$ and $K=M^d$. Under the rank-$R$ symmetric CP
parameterization in~\eqref{eq:cp_decomposition}, with shared factors
$\Psi^{(r)}\in\mathbb C^K$, the parameter complexity is
\begin{align}
\mathcal O(RK)=\mathcal O(RM^d).
\end{align}
An FFT-based forward evaluation has complexity
\begin{align}
\mathcal O\left(
N\log N+R(K+N\log N+pN)
\right),
\end{align}
or equivalently,
\[
\mathcal O\left(
RM^d+Rs^d(d\log s+p)
\right).
\]
\end{theorem}

\begin{proof}
The storage bound follows from storing $R$ factors of length
$K=M^d$, together with $R$ scalar CP weights.

For each rank component, define
\[
A_r=\Psi^{(r)}\odot V,
\qquad
B_r=\mathcal F^{-1}(A_r).
\]
By the $p$-fold convolution theorem, the CP-parameterized Volterra
operator can be evaluated as
\begin{align}
V'_p
=
\sum_{r=1}^{R}
\lambda_r\,
\mathcal F\!\left(B_r^p\right) \Longrightarrow v'_p
=
\sum_{r=1}^{R}\lambda_r B_r^p.
\end{align}
 
For each rank component, spectral filtering costs
$\mathcal O(K)$, the inverse FFT costs $\mathcal O(N\log N)$, and
the pointwise $p$-th power costs $\mathcal O(pN)$. Including the
input FFT, and one final FFT if a spectral output is required, gives
\[
\mathcal O\left(
N\log N+R(K+N\log N+pN)
\right).
\]
Substituting $N=s^d$ and $K=M^d$ proves the result.
\end{proof}

\begin{theorem}[TT Decomposition]
Let $K=M^d$ and $N=s^d$. A $p$-th order spectral kernel admits the
TT approximation
\begin{align}
H_p[\mathbf m_1,\ldots,\mathbf m_p]
\approx
\sum_{r_1=1}^{R_1}\cdots\sum_{r_{p-1}=1}^{R_{p-1}}
\prod_{j=1}^{p}
\Psi_j[r_{j-1},\mathbf m_j,r_j],
\end{align}
where $R_0=R_p=1$ and
\[
\Psi_j\in\mathbb C^{R_{j-1}\times K\times R_j}.
\]
For uniform TT rank $R$, the storage complexity is
\begin{align}
\mathcal O(pR^2K)=\mathcal O(pR^2M^d),
\end{align}
and an FFT-based forward evaluation has complexity
\begin{align}
\mathcal O\left(
N\log N+pR^2(K+N\log N+N)
\right).
\end{align}
\end{theorem}

\begin{proof}
The total number of kernel parameters is
\[
K\sum_{j=1}^{p}R_{j-1}R_j,
\]
which is bounded by $\mathcal O(pR^2K)$ under a uniform rank bound.

For each core slice, define
\begin{align}
A_{j,r_{j-1},r_j}[\mathbf m]
&=
\Psi_j[r_{j-1},\mathbf m,r_j]V[\mathbf m], \notag \\
B_{j,r_{j-1},r_j}
&=
\mathcal F^{-1}(A_{j,r_{j-1},r_j}). \notag
\end{align}
Fourier convolution duality converts the TT spectral convolution
into the pointwise spatial matrix chain
\begin{align}
v'_p[\mathbf n]
=
B_1[\mathbf n]B_2[\mathbf n]\cdots B_p[\mathbf n],
\end{align}
whose boundary dimensions are one. There are at most $pR^2$ core
slices. Their spectral filtering and inverse FFTs cost
\[
\mathcal O\left(pR^2(K+N\log N)\right),
\]
while the pointwise matrix-chain contractions cost
$\mathcal O(pR^2N)$. Including the input FFT proves the result.
\end{proof}

\begin{theorem}[Symmetric Tucker Decomposition]
Let $K=M^d$ and $N=s^d$. A permutation-symmetric spectral kernel
admits the Tucker approximation
\begin{align}
H_p
\approx
\mathcal C
\times_1\Psi
\times_2\Psi
\cdots
\times_p\Psi,
\end{align}
where
\[
\mathcal C\in\mathbb C^{R\times\cdots\times R},
\qquad
\Psi\in\mathbb C^{K\times R}.
\]
The dense-core storage complexity is
\begin{align}
\mathcal O(R^p+RK)
=
\mathcal O(R^p+RM^d).
\end{align}
An FFT-based forward evaluation has complexity
\begin{align}
\mathcal O\left(
N\log N+R(K+N\log N)+pR^pN
\right).
\end{align}
\end{theorem}

\begin{proof}
The shared factor matrix contains $RK$ parameters, while the dense
core contains $R^p$ parameters.

For each Tucker component, define
\[
A_r[\mathbf m]
=
\Psi[\mathbf m,r]V[\mathbf m],
\quad
B_r=\mathcal F^{-1}(A_r),
\quad
r=1,\ldots,R.
\]
The spatial output can then be evaluated as
\begin{align}
v'_p[\mathbf n]
=
\sum_{r_1,\ldots,r_p=1}^{R}
\mathcal C[r_1,\ldots,r_p]
\prod_{j=1}^{p}B_{r_j}[\mathbf n].
\end{align}
Constructing the $R$ filtered spatial features costs
$\mathcal O(R(K+N\log N))$. Evaluating the dense core contraction
at all $N$ spatial locations costs $\mathcal O(pR^pN)$. Including
the input FFT gives the stated bound.
\end{proof}

The preceding results show that structured tensor factorizations can substantially reduce the cost of parameterizing and evaluating high-order Volterra spectral kernels. For a fixed rank, the CP and TT formats replace the exponential dependence on the interaction order $p$ by linear dependence, while the Tucker format retains an $R^p$ contribution through its core tensor. These reductions come from restricting the kernel to a structured low-rank class, providing a practical trade-off between computational efficiency and expressive capacity.

Table~\ref{tab:complexity_comparison} compares the resulting resource requirements. Let
\[
K=M^d,\qquad N=s^d,\qquad L_N=N\log N,
\]
where $K$ is the number of retained Fourier modes and $N$ is the number of spatial grid points. The bounds include the Fourier transforms and the evaluation of the corresponding multilinear interactions.

\begin{table*}[t]
\centering
\caption{Complexity comparison of Volterra spectral operators.}
\label{tab:complexity_comparison}
\small
\begin{tabular}{lcc}
\toprule
\textbf{Parameterization}
& \textbf{Parameter Complexity}
& \textbf{Forward Complexity} \\
\midrule
Dense kernel
& $\mathcal{O}(K^p)$
& $\mathcal{O}(L_N+K^p)$ \\

Symmetric CP
& $\mathcal{O}(RK)$
& $\mathcal{O}\!\left(L_N+R(K+L_N+pN)\right)$ \\

Tucker with shared factors
& $\mathcal{O}(RK+R^p)$
& $\mathcal{O}\!\left(L_N+R(K+L_N)+pR^pN\right)$ \\

Tensor train
& $\mathcal{O}(pR^2K)$
& $\mathcal{O}\!\left(L_N+pR^2(K+L_N+N)\right)$ \\
\bottomrule
\end{tabular}

\vspace{0.15cm}
\footnotesize
Here, $K=M^d$, $N=s^d$, and
$L_N=N\log N=\mathcal{O}(d s^d\log s)$.
\end{table*}

Thus, CP and TT provide the most favorable dependence on the interaction
order for fixed rank. Tucker offers a more flexible core interaction but
retains an exponential dependence on $p$ through $R^p$. The practical
benefit of each factorization therefore depends on the ranks required to
achieve the desired approximation accuracy.

\section{Experiments}\label{sec:experiments}

\subsection{Experimental Setup}

We consider six benchmark datasets, summarized in Table~\ref{tab:datasets}. The Darcy flow dataset provides an elliptic operator learning problem and the two-dimensional incompressible Navier-Stokes dataset captures nonlinear spatio-temporal fluid dynamics. The one-dimensional Burgers' equation describes nonlinear advection with steep gradient formation. We further include one- and two-dimensional computational fluid dynamics (1DCFD and 2DCFD) benchmarks, which involve coupled multi-variable flow dynamics, as well as a one-dimensional reaction-diffusion dataset with nonlinear source interactions. These tasks span substantially different degrees of modal coupling and therefore provide a suitable test bed for the explicit multilinear spectral interactions introduced by VFNO. 

%We consider six benchmark datasets, summarized in Table~\ref{tab:datasets}. The Darcy flow dataset provides an elliptic operator learning problem and the two-dimensional incompressible Navier-Stokes dataset captures nonlinear spatio-temporal fluid dynamics. The one-dimensional Burgers' equation describes nonlinear advection with steep gradient formation. We further include one-dimensional computational fluid dynamics (1DCFD) benchmarks, which involve coupled multi-variable flow dynamics. These tasks span substantially different degrees of modal coupling and therefore provide a suitable test bed for the explicit multilinear spectral interactions introduced by VFNO. 

For each PDE benchmark, all models are trained for 300 epochs using the Adam optimizer with a batch size of 32. The initial learning rate is set to $10^{-3}$ and decayed using cosine annealing, with a weight decay of $10^{-4}$. By default, we set 4 operator layers with 32 hidden channels, as well as lifting and projection layers with 64. The relative $H^1$ loss is used as the training objective, while predictive accuracy is evaluated using the mean relative $L^2$ error over the test set. All experiments are conducted on a single NVIDIA GeForce RTX 4090 GPU using PyTorch 2.1.0.

\begin{table*}
    \centering
    \caption{Description of benchmark datasets. }
    \label{tab:datasets}
    \begin{tabular}{l c c c c c}
        \toprule
        Name & Dataset & Resolution & Training & Testing & Evaluation role \\
        \midrule
        Darcy & 2D Darcy flow & $32\times32$ & 1000 & 200 & Elliptic operator \\
        Navier-Stokes & 2D incompressible Navier-Stokes & $128\times128$ & 1000 & 200 & Nonlinear incompressible flow \\
        Burgers & 1D Burgers' equation & $1024, N_t=20$ & 1000 & 200 & Nonlinear transport/steep gradients \\
        1DCFD & 1D computational fluid dynamics & $1024, N_t=20$ & 1000 & 200 & Compressible multi-variable dynamics \\
        2DCFD & 2D computational fluid dynamics & $128\times128, N_t=10$ & 1000 & 200 & 2D compressible flow \\
        ReacDiff & 1D reaction-diffusion & $1024, N_t=20$ & 1000 & 200 & Nonlinear reaction-diffusion dynamics \\
        \bottomrule
    \end{tabular}
\end{table*}

\subsection{Effect of the Volterra Interaction Order}

To examine the contribution of explicit higher-order interactions, we construct controlled Volterra mappings with prescribed target orders. Let $Q$ denote the target order and $P$ is the maximum truncated order of the learned model. 

Periodic input functions $a(x)$ are generated from random Fourier expansions on $D=[0,1)$, using eight positive-frequency modes and a spatial resolution of $s=128$. The corresponding outputs are defined by
\begin{equation}
\begin{aligned}
    u(x)=\mathcal{G}_{Q}(a)(x)=\sum_{p=1}^{Q}\frac{\beta_p}{\eta_p}\big[(\kappa*a)(x)\big]^p, Q\in\{1,2,3,4\}, 
\end{aligned}
\end{equation}
where $*$ denotes periodic convolution, $\kappa$ is a normalized periodic Gaussian kernel with width $0.035$, and $(\beta_1,\beta_2,\beta_3,\beta_4)=(1.0,0.6,0.4,0.3)$. The factor $\eta_p$ normalizes each term by the root-mean-square magnitude of $(\kappa*a)^p$ over the training samples and spatial grid. Since convolution is linear, the $p$-th term is homogeneous of degree $p$, yielding a target mapping of prescribed maximum order $Q$.

To isolate the effect of $P$, we employ a single symmetric CP-factorized Volterra operator with rank $R=4$ per order and $M=8$ retained positive-frequency modes. Additional nonlinear activations and stacked operator blocks are excluded, so that the maximum polynomial degree is controlled directly by $P$. We evaluate all combinations of $Q,P\in\{1,2,3,4\}$, using the same input samples and partitions. 

\begin{figure*}[t]
    \centering
    \includegraphics[width=0.95\linewidth]{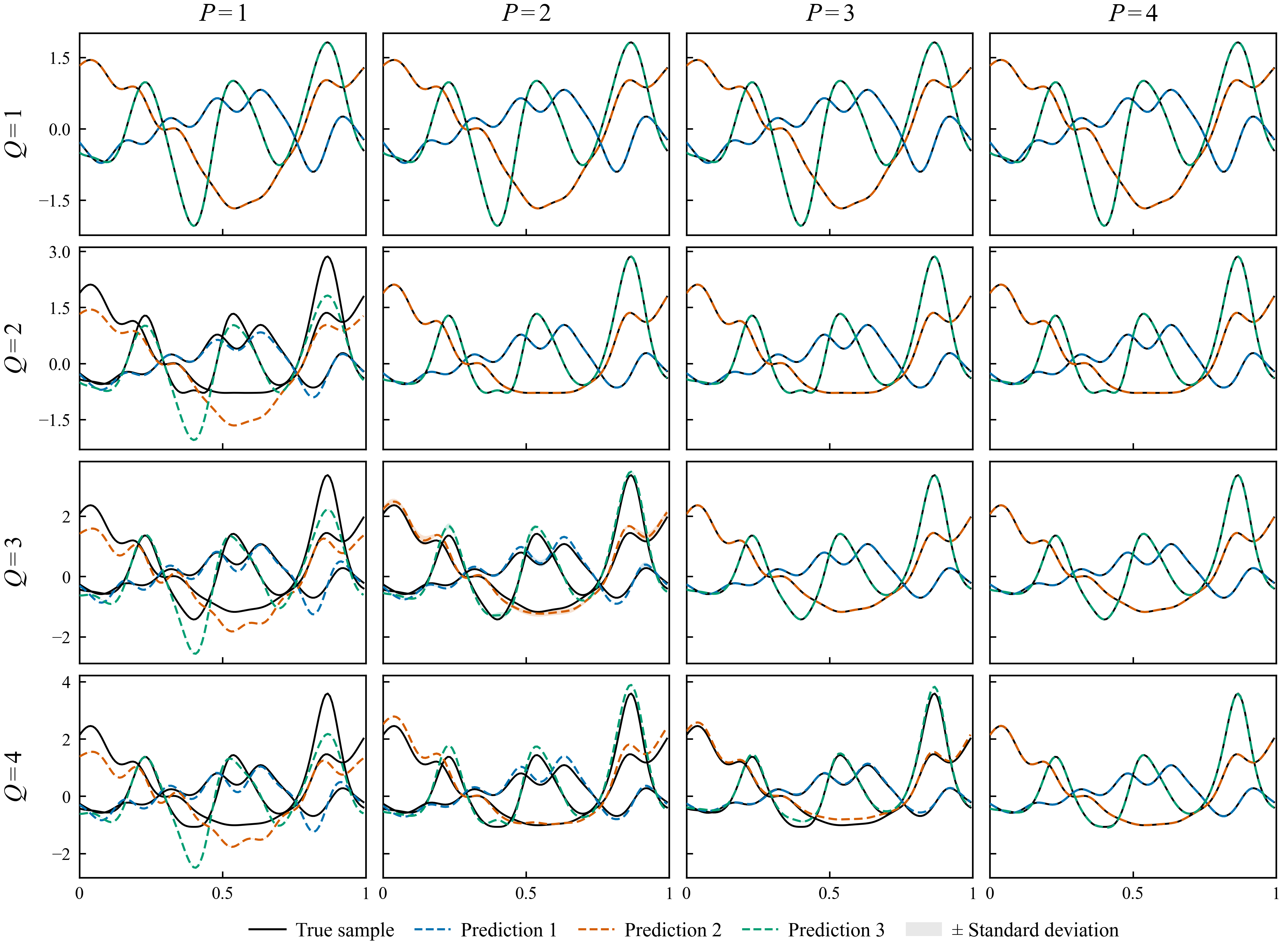}
    \caption{Prediction comparison for controlled Volterra mappings with different target orders $Q$ and model orders $P$. }
    \label{fig:volterra order}
\end{figure*}

\begin{table}[t]
    \centering
    \caption{Relative $L^2$ Errors for Controlled Volterra Mappings with Different Target and Model Orders. }
    \label{tab:volterra order}
    \begin{tabular}{c c c c c}
        \toprule
        \diagbox[width=5em, height=2em]{$Q$}{$P$} & 1 & 2 & 3 & 4 \\
        \midrule
        1 & \textbf{3.3678$\bm{e}$-6} & 2.6902$e$-5 & 4.2146$e$-4 & 3.2356$e$-4 \\
        2 & 0.3908 & \textbf{2.9222$\bm{e}$-4} & 5.2348$e$-4 & 6.6331$e$-4 \\
        3 & 0.3842 & 0.1732 & \textbf{1.1247$\bm{e}$-3} & 1.4378$e$-3 \\
        4 & 0.4410 & 0.2002 & 0.0906 & \textbf{3.8459$\bm{e}$-3} \\
        \bottomrule
    \end{tabular}
\end{table}

As shown in Table \ref{tab:volterra order}, the lowest error for each target order is achieved at $P=Q$. Models with insufficient order exhibit substantially larger errors, underscoring the significance of incorporating the requisite higher-order interactions. 
To illustrate this point, consider the case of $Q=4$. In this scenario, an increase in $P$ from 3 to 4 results in a reduction of the error from $9.06\times10^{-2}$ to $3.8459\times10^{-3}$. Analogous enhancements emerge upon increasing $P$ from 1 to 2 for $Q=2$ and from 2 to 3 for $Q=3$. Nevertheless, it is important to note that increasing $P$ remains beneficial even when $P<Q$. For example, for $Q=4$, the error decreases progressively as $P$ increases from 1 to 2 and then to 3. This observation signifies that the incorporation of additional interaction orders enhances the approximation, even before the full target order is attained. Besides, increasing $P$ beyond $Q$ provides no further improvement under the present training settings. Fig.~\ref{fig:volterra order} provides a visual representation of these observations. As the value of $P$ approaches $Q$, the predicted profiles demonstrate a greater degree of conformity to the reference curves, with a reduction in discrepancies and an enhancement in the congruence of shape. These results suggest choosing $P\geq Q$ to capture the required interactions, with $P=Q$ preferred to avoid unnecessary higher-order terms. 

Overall, this controlled experiment provides evidence that explicit higher-order Volterra terms improve the approximation of nonlinear mappings, supporting the design of the proposed VFNO.

\subsection{Main Comparison}

We compare VFNO against FNO~\cite{FNO}, UNO~\cite{UNO}, AM-FNO (MLP)~\cite{AM-FNO}, U-FNO~\cite{U-FNO}, and three variants of Tensorized FNO~\cite{TFNO-CP} employing CP, TT, and Tucker decompositions, denoted by TFNO-CP, TFNO-TT, and TFNO-Tucker, respectively. These variants enable comparisons with the corresponding tensor parameterizations of VFNO. Table~\ref{tab:main comparison} reports the relative $L^2$ test errors as mean $\pm$ standard deviation over 10 independent runs with different random seeds. For each PDE benchmark, all models are trained and evaluated at the same spatial resolution. Means are reported in decimal form, while standard deviations are expressed as percentages. The lowest mean error for each benchmark is highlighted in bold. 

\begin{table*}
    \centering
    \setlength{\tabcolsep}{4pt}
    \caption{The relative $L^2$ errors of different models on six PDE benchmarks. Results are reported as mean $\pm$ standard deviation (\%). }
    \label{tab:main comparison}
    \begin{tabular}{l c c c c c c c}
        \toprule
        Model & Order & Darcy & Navier-Stokes & Burgers & 1DCFD & 2DCFD & ReacDiff \\
        \midrule
        FNO & $P=1$ & 0.0635 $\pm$ 0.1110 & 0.0935 $\pm$ 0.3771 & 0.0224 $\pm$ 0.1061 & 0.0523 $\pm$ 0.1861 & 0.1027 $\pm$ 0.2553 & 9.3443$e$-3 $\pm$ 1.8577$e$-3 \\
        TFNO-CP & $P=1$ & 0.0622 $\pm$ 0.1771 & 0.0917 $\pm$ 0.4849 & 0.0218 $\pm$ 0.1686 & 0.0602 $\pm$ 0.2337 & 0.1634 $\pm$ 0.8945 & 1.3663$e$-2 $\pm$ 8.7065$e$-4 \\
        TFNO-TT & $P=1$ & 0.0626 $\pm$ 0.1582 & 0.1169 $\pm$ 1.4195 & 0.0209 $\pm$ 0.1328 & 0.0509 $\pm$ 0.3367 & 0.1463 $\pm$ 2.0625 & 1.2052$e$-2 $\pm$ 2.1397$e$-3 \\
        TFNO-Tucker & $P=1$ & 0.0578 $\pm$ 0.2121 & 0.0909 $\pm$ 1.3171 & 0.0214 $\pm$ 0.1702 & 0.0514 $\pm$ 0.3204 & 0.1123 $\pm$ 0.4359 & 7.0681$e$-3 $\pm$ 1.7867$e$-3 \\
        UNO & $P=1$ & 0.0605 $\pm$ 0.1454 & 0.0877 $\pm$ 0.2210 & 0.0216 $\pm$ 0.1301 & 0.0617 $\pm$ 0.3552 & 0.0950 $\pm$ 0.2328 & 6.3753$e$-3 $\pm$ 1.4601$e$-3 \\
        U-FNO & $P=1$ & 0.0496 $\pm$ 0.1246 & 0.0634 $\pm$ 0.2421 & 0.0737 $\pm$ 1.1995 & 0.0688 $\pm$ 0.5429 & 0.1015 $\pm$ 0.2365 & 8.1311$e$-3 $\pm$ 2.9175$e$-3 \\
        AM-FNO (MLP) & $P=1$ & \textbf{0.0328 $\pm$ 0.0576} & 0.0456 $\pm$ 0.5568 & 0.0217 $\pm$ 0.2223 & 0.0370 $\pm$ 0.1638 & 0.1210 $\pm$ 1.3651 & 6.1282$e$-3 $\pm$ 7.0871$e$-4 \\
        VFNO-CP (our) & $P=2$ & 0.0547 $\pm$ 0.1411 & 0.0369 $\pm$ 0.1051 & 0.0194 $\pm$ 0.1598 & 0.0301 $\pm$ 0.1189 & 0.0844 $\pm$ 0.1606 & 5.7429$e$-3 $\pm$ 4.6419$e$-4 \\
        VFNO-TT (our) & $P=2$ & 0.0542 $\pm$ 0.1637 & 0.0374 $\pm$ 0.1033 & \textbf{0.0188 $\pm$ 0.1516} & 0.0299 $\pm$ 0.1655 & 0.0848 $\pm$ 0.2033 & 5.6116$e$-3 $\pm$ 9.4560$e$-4 \\
        VFNO-Tucker (our) & $P=2$ & 0.0549 $\pm$ 0.1727 & \textbf{0.0365 $\pm$ 0.0958} & 0.0190 $\pm$ 0.1448 & 0.0314 $\pm$ 0.1593 & \textbf{0.0838 $\pm$ 0.0862} & 5.6815$e$-3 $\pm$ 5.2444$e$-4 \\
        VFNO-CP (our) & $P=3$ & 0.0554 $\pm$ 0.1680 & 0.0373 $\pm$ 0.1094 & 0.0191 $\pm$ 0.1082 & \textbf{0.0298 $\pm$ 0.1095} & 0.0857 $\pm$ 0.2352 & \textbf{5.4847$\bm{e}$-3 $\pm$ 1.0706$\bm{e}$-3} \\
        \bottomrule
    \end{tabular}
    
    \vspace{0.15cm}
        \footnotesize
        %\raggedright
        %Means are reported in decimal form, whereas standard deviations are expressed as percentages. Bold entries indicate the lowest mean error for each benchmark.
        Note that means are reported as decimals and standard deviations as percentages. Bold entries indicate the lowest mean error for each benchmark.
\end{table*}

\begin{figure*}[t]
    \centering
    \includegraphics[width=0.95\linewidth]{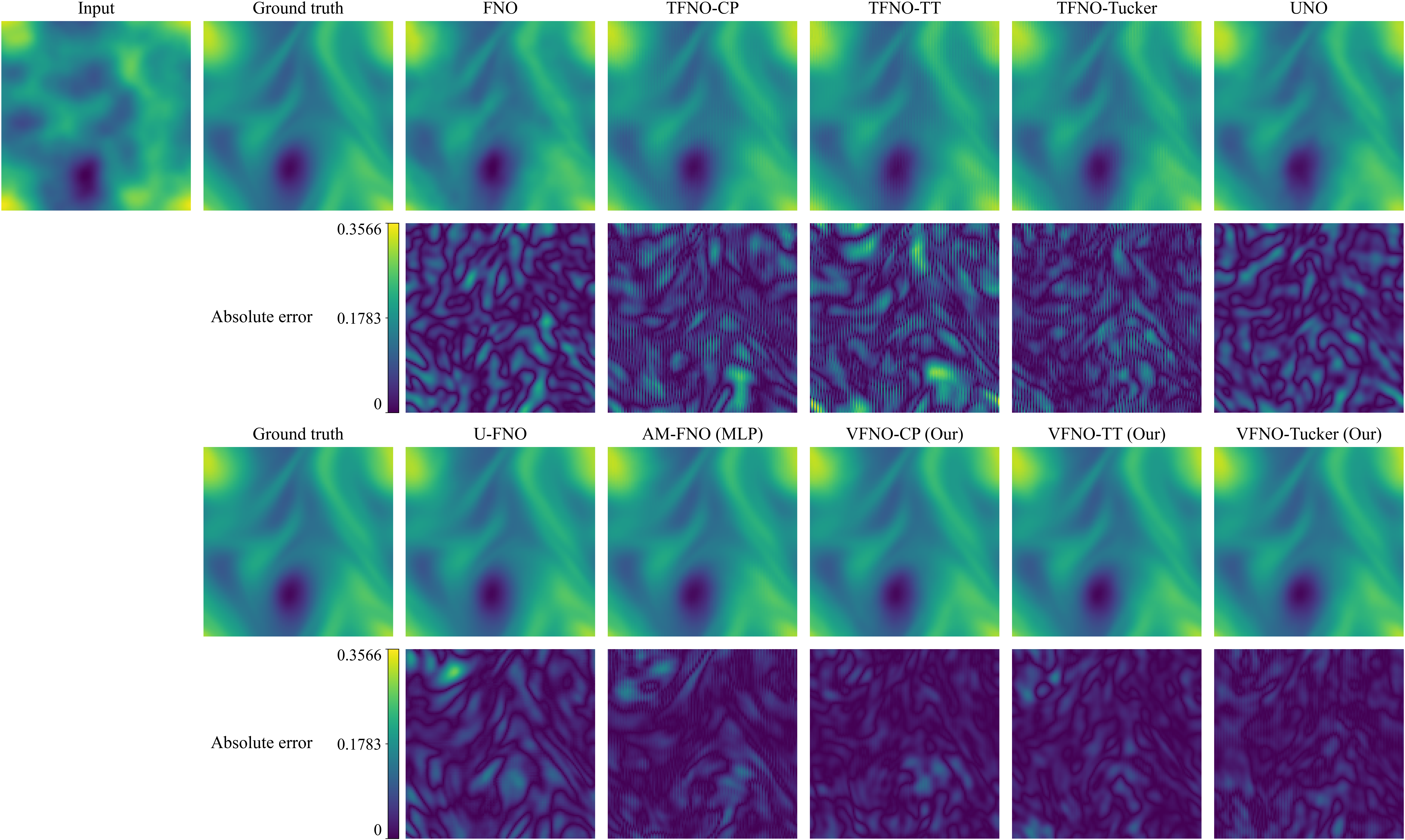}
    \caption{Comparison of model predictions and absolute errors on the Navier-Stokes benchmark. The input field is shown in the upper-left corner. Within each group, the upper row displays ground truth and predictions and the lower row shows the corresponding absolute errors. Our VFNO variants use $P=2$.}
    \label{fig:ns-prediction}
\end{figure*}

As shown in Table~\ref{tab:main comparison}, our VFNO variants demonstrate superior performance in almost all PDE benchmarks in comparison to vanilla FNO. Specifically, on Darcy flow, VFNO-TT with $P=2$ performs best among the VFNO variants, reducing the error from $0.0635$ to $0.0542$, an improvement of approximately $14.6\%$ over FNO. All VFNO variants outperform the three TFNO baselines, although AM-FNO (MLP) achieves the lowest overall error. 
On Navier-Stokes, all VFNO variants outperform the baselines. VFNO-Tucker with $P=2$ achieves the lowest error of $0.0365$, corresponding to reductions of approximately $61.0\%$ relative to FNO and $20.0\%$ relative to AM-FNO (MLP). The CP and TT variants achieve comparable accuracy, indicating that the improvements extend across all three decomposition formats. On Burgers, VFNO-TT with $P=2$ achieves the lowest error of $0.0188$, reducing the error by approximately $16.1\%$ relative to FNO. On 1DCFD, VFNO-CP with $P=3$ achieves the best result of $0.0298$, improving upon FNO and AM-FNO (MLP) by approximately $43.0\%$ and $19.5\%$, respectively. The remaining VFNO variants also outperform all baselines on both tasks. Similarly, VFNO-Tucker with $P=2$ and VFNO-CP with $P=3$ achieve the lowest mean relative $L^2$ errors on 2DCFD and ReacDiff, respectively. Overall, VFNO variants attain the lowest reported mean errors in most benchmarks, supporting the effectiveness of explicit higher-order Volterra interactions in learning nonlinear PDE operators. 

Fig.~\ref{fig:ns-prediction} complements these results by comparing predictions and absolute error maps for a fixed Navier-Stokes test sample. Although the predictions reproduce similar overall flow structures, the error maps reveal smaller errors over much of the domain for the VFNO variants. These observations are consistent with the quantitative results.

\subsection{Ablation Study}

We conduct ablation experiments to distinguish the contribution of explicit higher-order Volterra interactions from that of the enhanced architecture adopted from AM-FNO (MLP). We compare FNO with four VFNO configurations, including VFNO-CP, VFNO-TT, and VFNO-Tucker with $P=2$, and VFNO-CP with $P=3$. Each configuration is evaluated both with and without architectural enhancement, while keeping its spectral operator configuration unchanged. Thus, within each architectural setting, comparisons between FNO and VFNO assess the effect of introducing the proposed Volterra spectral operators. 

As shown in Table~\ref{tab:ablation}, VFNO generally outperforms FNO across the reported PDE benchmarks for both architectural configurations, although the gains vary with the decomposition format and interaction order. These results support the effectiveness of explicit higher-order Volterra interactions in approximating nonlinear operator mappings. 

\begin{table*}[t]
    \centering
    \caption{The relative $L^2$ errors on six PDE benchmarks in an ablation study evaluating the effectiveness of Volterra spectral operators. }
    \label{tab:ablation}
    \setlength{\tabcolsep}{4pt}
    \begin{tabularx}{\textwidth}{X l
        >{\centering\arraybackslash}p{1.25cm}
        >{\centering\arraybackslash}p{1.25cm}
        >{\centering\arraybackslash}p{1.5cm}
        >{\centering\arraybackslash}p{1.25cm}
        >{\centering\arraybackslash}p{1.25cm}
        >{\centering\arraybackslash}p{1.25cm}
        >{\centering\arraybackslash}p{1.25cm}}%{l l c c c c c c c}
        \toprule
        Architecture & Model & Order
        & Darcy & \mbox{Navier-Stokes} & Burgers
        & 1DCFD & 2DCFD & ReacDiff \\
        \midrule

        \multirow{5}{*}{Without architectural enhancement}
        & FNO
        & $P=1$ & 0.0623 & 0.0924
        & 0.0215 & 0.0537 & 0.1043 & 9.8975$e$-3 \\

        & VFNO-CP (our)
        & $P=2$ & \textbf{0.0606} & 0.0883 & 0.0181 & 0.0472 & 0.1034 & 7.1515$e$-3 \\

        & VFNO-TT (our)
        & $P=2$ & 0.0608 & 0.0925 & \textbf{0.0169} & 0.0436 & \textbf{0.0994} & \textbf{6.5025$\bm{e}$-3} \\

        & VFNO-Tucker (our)
        & $P=2$ & 0.0617 & \textbf{0.0871} & 0.0178 & 0.0443 & 0.1021 & 7.2640$e$-3 \\

        & VFNO-CP (our)
        & $P=3$ & 0.0627 & 0.0876 & 0.0182 & \textbf{0.0431} & 0.1006 & 7.5711$e$-3 \\

        \midrule

        \multirow{5}{*}{With architectural enhancement}
        & FNO
        & $P=1$ & 0.0538 & 0.0364 & 0.0201 & 0.0303 & 0.0835 & 1.1032$e$-2 \\

        & VFNO-CP (our)
        & $P=2$ & 0.0543 & \textbf{0.0356} & \textbf{0.0165} & 0.0280 & 0.0838 & 5.4946$e$-3 \\

        & VFNO-TT (our)
        & $P=2$ & 0.0558 & 0.0364 & 0.0166 & 0.0298 & \textbf{0.0817} & 5.9334$e$-3 \\

        & VFNO-Tucker (our)
        & $P=2$ & 0.0551 & 0.0375 & 0.0171 & 0.0294 & 0.0829 & 4.5261$e$-3 \\

        & VFNO-CP (our)
        & $P=3$ & \textbf{0.0532} & 0.0367 & 0.0175 & \textbf{0.0275} & 0.0830 & \textbf{4.0711$\bm{e}$-3} \\

        \bottomrule
    \end{tabularx}
\end{table*}

\subsection{Cross-Resolution Generalization}

\begin{table}[t]
    \centering
    \caption{Cross-resolution generalization on Darcy flow. }
    \label{tab:cross_resolution}

    \begin{tabular}{lc ccc c}
        \toprule
        
        Model & Order 

          & $32\times32^{\ast}$
          & $64\times64$
          & $128\times128$
          \\
        \midrule

        FNO         & $P=1$ & 0.0623 & 0.0715 & 0.0847 \\
        VFNO-CP     & $P=2$ & 0.0543 & 0.0650 & 0.0800 \\
        VFNO-TT     & $P=2$ & 0.0558 & 0.0664 & 0.0810 \\
        VFNO-Tucker & $P=2$ & 0.0554 & 0.0682 & 0.0862 \\
        VFNO-CP     & $P=3$ & \textbf{0.0532} & \textbf{0.0644} & \textbf{0.0795} \\
        VFNO-TT     & $P=3$ & 0.0554 & 0.0671 & 0.0826 \\
        VFNO-Tucker & $P=3$ & 0.0553 & 0.0678 & 0.0876 \\
        \bottomrule
    \end{tabular}

    \vspace{0.15cm}
        \footnotesize
        Column headings indicate test resolutions, and $\ast$ marks the training resolution. Bold entries indicate the lowest error in each column.
\end{table}

\begin{figure*}[ht]
    \centering
    \includegraphics[width=0.95\linewidth]{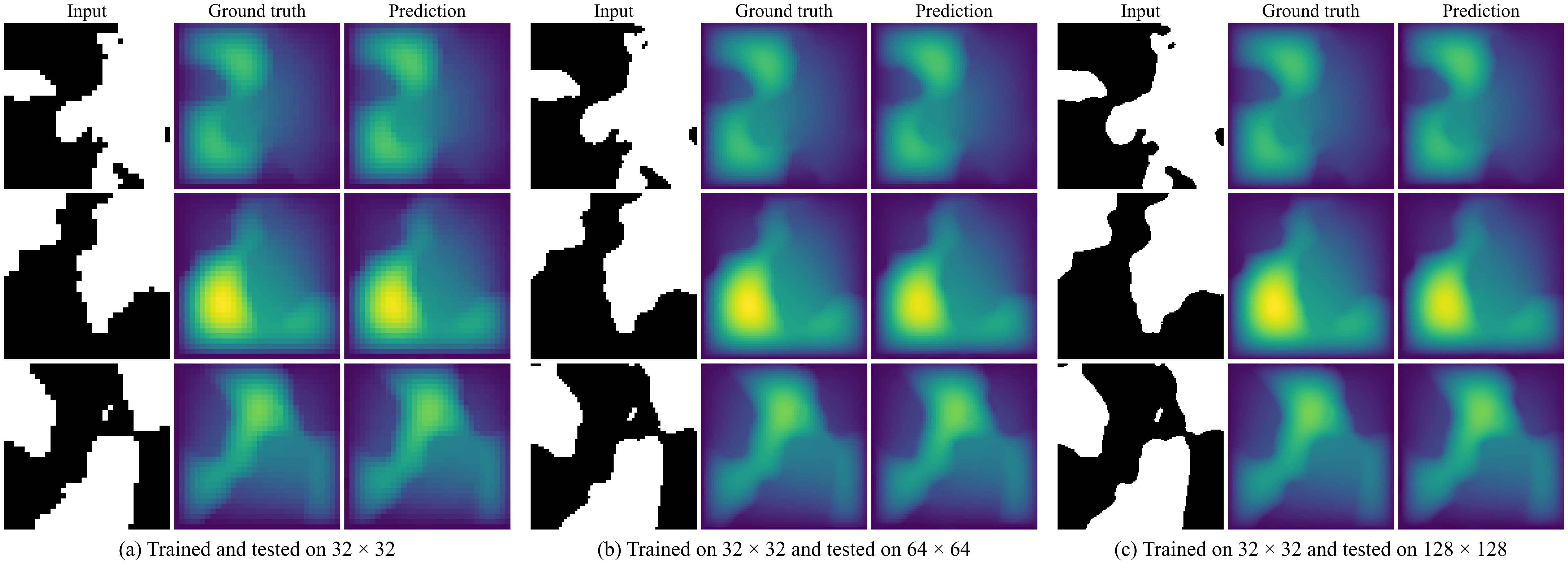}
    \caption{Cross-resolution predictions of VFNO-CP with $P=3$ on the Darcy flow. The model is trained at $32\times32$ resolution and evaluated at (a) $32\times32$, (b) $64\times64$, and (c) $128\times128$, without retraining. Each subplot shows the input fields, reference solutions, and model predictions for three test samples.}
    \label{fig:cross-resolution}
\end{figure*}

We further investigate whether models trained on a fixed spatial grid can be evaluated at unseen resolutions without retraining. 
All models are trained at \(s_{\mathrm{train}}=32\) and evaluated at \(s_{\mathrm{test}}\in\{32,64,128\}\), where \(s\) denotes the number of grid points per spatial dimension. 
Table \ref{tab:cross_resolution} reports the relative \(L^2\) error of the compared models and Fig. \ref{fig:cross-resolution} visualizes the predictions of VFNO-CP with \(P=3\). This demonstrates that our model consistently outperforms FNO and maintains strong performance across resolutions.

\subsection{Stability experiments}
\begin{figure*}
    \centering
    \includegraphics[width=0.95\linewidth]{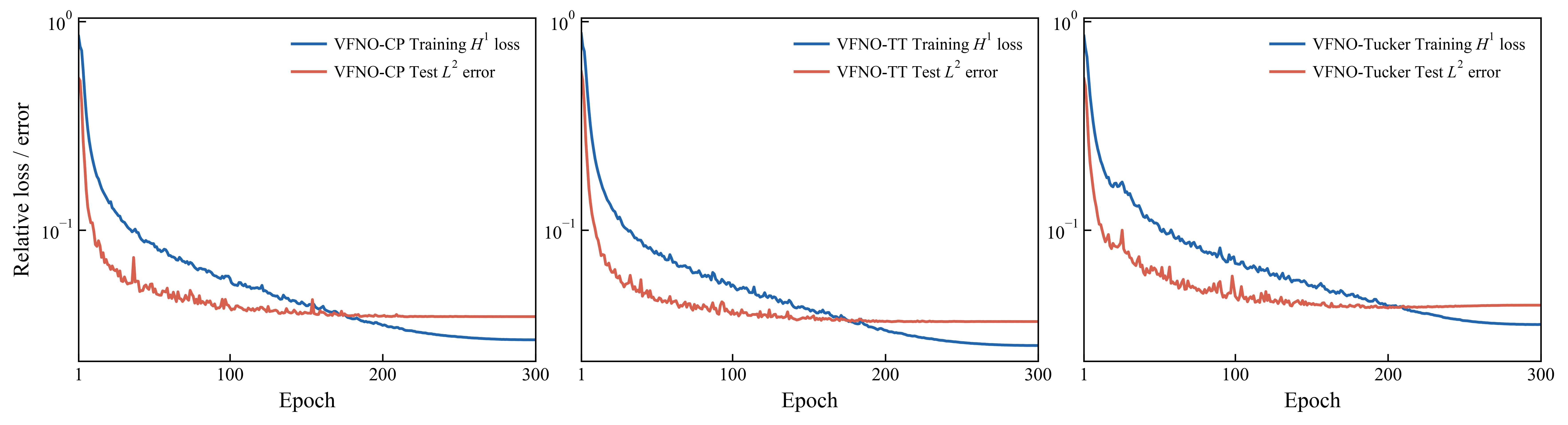}
    \caption{Convergence of VFNO-CP, VFNO-TT, and VFNO-Tucker on the Navier-Stokes benchmark with $P=2$. The vertical axes use a logarithmic scale.}
    \label{fig:volterra stability}
\end{figure*}

We examine the convergence of the three VFNO variants on the Navier-Stokes with the maximum interaction order fixed at \(P=2\). As illustrated in Fig.~\ref{fig:volterra stability}, the relative \(H^1\) training loss and the relative \(L^2\) test error are recorded at each epoch over a period of 300 epochs. All three variants demonstrate a rapid initial decrease in both quantities, subsequently leading to a steady convergence towards a plateau with diminished fluctuations. These observations indicate consistent convergence across the three variants in this run. 

\section{Conclusion}\label{sec:conclusion}
In this work, we propose the Volterra-Fourier Neural Operator (VFNO), which introduces explicit higher-order spectral interactions through truncated Volterra expansions. To reduce the parameterization cost of higher-order Volterra kernels, we employ CP, TT, and Tucker decompositions, yielding three variants of the proposed framework. Controlled experiments with prescribed target orders demonstrate the importance of including the required interaction terms. As suggested by our experiments across various PDE benchmarks, our VFNO generally improves approximation accuracy over FNO. Ablation experiments further support the effectiveness of the Volterra spectral operators under different architectures. In addition, cross-resolution experiments on Darcy flow demonstrate the applicability of VFNO to unseen spatial discretizations without retraining. Overall, these findings highlight the value of explicit higher-order spectral interactions for learning nonlinear operators, and our work provides a foundation for further exploration of higher-order neural operator architectures. Future work will investigate adaptive interaction-order selection and more efficient computation of high-order kernels. 

\bibliographystyle{unsrt}
%\bibliography{manuscript-arXiv/references}

\vfill

\onecolumn
%\appendices
\appendix
\section*{Symbols and descriptions}

\begin{table*}[h]
\centering
\caption{Summary of Primary Mathematical Notations}
\label{tab:notations}

\begin{tabularx}{\textwidth}{
    @{}
    >{\raggedright\arraybackslash}p{0.18\textwidth}
    >{\arraybackslash}X
    @{}
}
\toprule
\textbf{Notation} & \textbf{Description} \\

\midrule
\multicolumn{2}{@{}l@{}}{
    \textit{General Mathematical Sets, Indices, and Operations}
} \\

$\mathbb{R},\mathbb{Z},\mathbb{C}$ & Sets of real numbers, integers, and complex numbers, respectively. \\

$N_b,\ b$ & Number of training input--output pairs and sample index, $b=1,\ldots,N_b$. \\

$L,\ l$ & Number of neural operator layers and layer index, $l=1,\ldots,L$. \\

$P,\ p$ & Maximum retained Volterra interaction order and interaction-order index, $p=1,\ldots,P$. \\

$j$ & Input-branch index within a $p$-th order interaction, $j=1,\ldots,p$. \\

$d,\ q$ & Spatial dimension and coordinate-axis index, $q=1,\ldots,d$. \\

$R,\ r$ & Prescribed uniform tensor decomposition rank (CP, TT, or Tucker rank) and rank component index. \\

$R_j, r_j$ & The rank associated with $j$-th mode (the TT with boundary ranks $R_0=R_p=1$) and its rank internal summation index. \\

$i$ & Imaginary unit satisfying $i^2=-1$. \\

$\overline{(\cdot)}$ & Complex conjugation, applied entrywise to arrays. \\

$\langle\cdot,\cdot\rangle$ & Euclidean inner product of coordinate or frequency vectors. \\

$|\cdot|$ & Cardinality when applied to a finite set. \\

$\equiv\pmod{T}$ & Componentwise congruence modulo the number $T$ of grid points per coordinate. \\

$\circ,\ \otimes$ & Operator composition and tensor outer product, respectively. \\

$\odot,\ *$ & Entrywise multiplication and periodic convolution, respectively. \\

$\mathcal{O}(\cdot),\ \sim$ & Asymptotic upper-bound notation and asymptotic equivalence, respectively. \\

\midrule
\multicolumn{2}{@{}l@{}}{
    \textit{Operator Learning and Function Spaces}
} \\

$D$ & Bounded physical spatial domain with spatial dimension $d$. \\

$x,y$ & Continuous spatial coordinate vectors in $D$. \\

$\mathcal{A},\mathcal{U},\mathcal{V}$ & Input, output, and latent function spaces, respectively. \\

$a(x),u(x)$ & Input function and corresponding target solution field. \\

$a^{(b)},u^{(b)}$ & The $b$-th training input-output pair. \\

$v^{(l)}(x)$ & Latent feature field at operator-layer index $l$. \\

$d_a,d_u,d_v$ & Channel dimensions of the input, output, and latent fields, respectively. \\

$\mathcal{G},\mathcal{G}_{\theta}$ & Ground-truth solution operator and its parameterized neural approximation. \\

$\theta\in\Theta$ & Trainable network parameters in the parameter space $\Theta$. \\

$\mathcal{P},\mathcal{L}^{(l)},\mathcal{Q}$ & Lifting operator $\mathcal{A}\to\mathcal{V}$, $l$-th operator layer $\mathcal{V}\to\mathcal{V}$, and projection operator $\mathcal{V}\to\mathcal{U}$. \\

$W^{(l)}$ &  Local linear transformation / residual connection matrix in the $l$-th layer. \\

$W_1^{(l)},W_2^{(l)}$ & Pointwise linear maps in the enhanced VFNO block. \\

$b_1^{(l)},b_2^{(l)}$ & Biases associated with the enhanced block's pointwise maps. \\

$\phi$ & Parameters of the integral kernel network. \\

$\mathcal{K}(a;\phi),\kappa_{\phi}$ & Integral operator and its parameterized integral kernel. \\

$\sigma,\sigma_l$ & Pointwise activation and layer-dependent output activation; $\sigma_l$ is the identity in the final operator layer. \\

$\mathcal{F},\mathcal{F}^{-1}$ & Continuous / Discrete forward and inverse Fourier transform operators. \\

$\mathcal{R}_{\phi}^{(l)}(\mathbf{k})$ & Learnable Fourier multiplier at frequency $\mathbf{k}$ in the $l$-th FNO layer. \\

$\|\cdot\|_{\mathcal{U}}$ & Output-space norm used in the empirical training objective. \\

$L^2,H^1$ & Square-integrable function space and first-order Sobolev space, respectively. \\

$C_{\mathrm{in}},C_{\mathrm{out}}$ & Input and output channel counts used in multichannel complexity estimates. \\

\bottomrule
\end{tabularx}
\end{table*}

\begin{table*}[!t]
\centering
\addtocounter{table}{-1}

\ifdefined\theHtable
    \renewcommand{\theHtable}{
        \arabic{table}.notationpartthree
    }
\fi

\caption{Summary of Primary Mathematical Notations (Continued)}

\begin{tabularx}{\textwidth}{
    @{}
    >{\raggedright\arraybackslash}p{0.18\textwidth}
    >{\arraybackslash}X
    @{}
}
\toprule
\textbf{Notation} & \textbf{Description} \\

\midrule
\multicolumn{2}{@{}l@{}}{
    \textit{Volterra Series and Spectral Representations}
} \\

$s,\ T,\ N=s^d$ & Number of spatial grid points per coordinate, discrete period notation, with $T=s$ in the discrete theory, and total number of spatial grid points, respectively. \\

$G=(\mathbb{Z}/T\mathbb{Z})^d$ & Discrete periodic spatial group and corresponding DFT frequency-index group. \\

$\mathbf{n}=(n_1,\ldots,n_d)$ & Discrete spatial multi-index in $G$. \\

$\boldsymbol{\tau}_j =(\tau_{1,j},\ldots,\tau_{d,j})$ & Spatial lag vector associated with input branch $j$. \\

$\mathbf{k}=(k_1,\ldots,k_d)$ & Discrete output-frequency multi-index. \\

$\mathbf{m}_j=(m_{1,j},\ldots,m_{d,j})$ & Discrete input-frequency multi-index of branch $j$. \\

$v[\mathbf{n}],v'[\mathbf{n}]$ & Discrete input and output fields of a Volterra operator. \\

$V[\mathbf{m}],V'[\mathbf{k}]$ & DFT coefficients of the input and output fields, respectively. \\

$v_p'[\mathbf{n}],V_p'[\mathbf{k}]$ & Spatial response and output spectrum contributed by the $p$-th order Volterra term. \\

$h_0,h_1,h_p$ & Constant zeroth-order bias, first-order spatial convolution kernel, and $p$-th order spatial Volterra kernel, respectively. \\

$\mathcal{H}_p$ & Array representation of $h_p$, with $p$ grouped spatial-lag indices or $dp$ scalar coordinate indices. \\

$H_p$ & $pd$-dimensional DFT of $h_p$, viewed as a $p$-mode tensor after grouping each $d$-dimensional frequency vector into one index. \\

$K_q$ & Spatial memory length along coordinate $q$; the one-dimensional memory length is denoted by $K_1$. \\

$M,\Lambda_M$ & Number of retained frequency indices per coordinate and retained frequency set, with $|\Lambda_M|=M^d$. The set is closed under negation when Hermitian constraints are imposed. \\

$K=|\Lambda_M|=M^d$ & Total number of retained frequency vectors. \\

$\mathcal{A}_{\mathbf{k}}$ & Admissible interaction set $\{(\mathbf{m}_1,\ldots,\mathbf{m}_p)\in\Lambda_M^p: \sum_{j=1}^{p}\mathbf{m}_j \equiv\mathbf{k}\pmod{T}\}$. \\

$\|\cdot\|_{\infty}$ & Maximum absolute coordinate norm, using specified signed representatives for frequency indices. \\

$\mathcal{S}_p,\rho$ & Permutation group on $p$ input branches and a permutation $\rho\in\mathcal{S}_p$. \\

$h_p^{\mathrm{sym}},H_p^{\mathrm{sym}}$ & Permutation-symmetrized spatial kernel and its DFT. \\

$P(\mathbf{n}; \boldsymbol{\tau}_1,\ldots,\boldsymbol{\tau}_p)$ & Temporary product notation $\prod_{j=1}^{p}v[\mathbf{n}-\boldsymbol{\tau}_j]$ in Theorem~\ref{thm:volterra-symmetrization}; distinct from the maximum order $P$. \\

$h_p^{\mathrm{R}},h_p^{\mathrm{I}}$ & Real and imaginary parts of the spatial kernel, with $h_p=h_p^{\mathrm{R}}+ih_p^{\mathrm{I}}$. \\

$\mathcal{K}_{\mathrm{sc}}$ & Self-conjugate frequency set $\{\mathbf{k}\in G: -\mathbf{k}\equiv\mathbf{k}\pmod{T}\}$; equal to $\{0,T/2\}^d$ for even $T$. \\

$C_p=\binom{K+p-1}{p}$ & Number of frequency multisets of size $p$, equal to the number of independent complex coefficients of a permutation-symmetric kernel before imposing Hermitian symmetry. \\

$F_p$ & Number of size-$p$ frequency multisets fixed by joint frequency negation. \\

$q_{\mathrm{sc}}$ & Number of individually self-conjugate frequencies in $\Lambda_M$, given by $|\Lambda_M\cap\mathcal{K}_{\mathrm{sc}}|$. \\

$z,[z^p]$ & Formal generating-function variable and extraction of the coefficient of $z^p$. \\

\midrule
\multicolumn{2}{@{}l@{}}{
    \textit{Low-Rank Tensor Decompositions}
} \\

$\psi_j^{(r)},\psi^{(r)}$ & Branch-dependent and shared spatial CP factors, respectively. \\

$\Psi_j^{(r)},\Psi^{(r)}$ & Branch-dependent and shared spectral CP factors, respectively. \\

$\lambda_r$ & Weight of CP component $r$; included explicitly in the weighted CP representation. \\

$\Psi_j$ & The $j$-th TT core, of size $R_{j-1}\times K\times R_j$; distinct from the CP factor $\Psi_j^{(r)}$. \\

$\mathcal{C},\Psi$ & Tucker core and shared factor matrix, of sizes $R\times\cdots\times R$ and $K\times R$, respectively; the core is permutation symmetric in the symmetric Tucker model. \\

$\times_j$ & Tensor--matrix multiplication along mode $j$. \\

$A_r,B_r$ & Filtered spectrum and corresponding spatial feature in the CP or Tucker parameterization, defined locally in each theorem, with $B_r=\mathcal{F}^{-1}(A_r)$. \\

$A_{j,r_{j-1},r_j}$ & TT core-slice filtered spectrum, $A_{j,r_{j-1},r_j}[\mathbf{m}] =\Psi_j[r_{j-1},\mathbf{m},r_j]V[\mathbf{m}]$. \\

$B_{j,r_{j-1},r_j}$ & Spatial feature obtained from a TT core-slice filtered spectrum, $B_{j,r_{j-1},r_j} =\mathcal{F}^{-1}(A_{j,r_{j-1},r_j})$. \\

$B_j[\mathbf{n}]$ & Matrix of TT spatial features with entries $B_{j,r_{j-1},r_j}[\mathbf{n}]$, of size $R_{j-1}\times R_j$. \\

\midrule
\multicolumn{2}{@{}l@{}}{
    \textit{Controlled Experiments and Evaluation}
} \\

$Q,\mathcal{G}_Q$ & Maximum order of the controlled target mapping and corresponding target operator. \\

$\beta_p,\eta_p$ & Coefficient of target term $p$ and its training-set root-mean-square normalization factor. \\

$s_{\mathrm{train}},s_{\mathrm{test}}$ & Numbers of grid points per coordinate at training and testing resolutions. \\

$N_t$ & Total number of time frames per sample, including both historical input frames and future prediction frames. \\

\bottomrule
\end{tabularx}
\end{table*}

\end{document}